\RequirePackage{fix-cm}
\documentclass[]{interact}

\usepackage{epstopdf}
\usepackage[caption=false]{subfig}
\usepackage[natbibapa,nodoi]{apacite}
\theoremstyle{plain}
\newtheorem{theorem}{Theorem}[section]

\newtheorem{proposition}[theorem]{Proposition}

\theoremstyle{definition}

\theoremstyle{remark}

\newcommand{\tran}{^{\top\kern-\scriptspace}}

\usepackage{algorithm, algpseudocode} 
\usepackage{xcolor}
\usepackage{hyperref}

\renewcommand{\doi}[1]{\url{https://doi.org/#1}}
    
\begin{document}

\title{Graph-regularized deep tensor decomposition for multi-view clustering of heterogeneous healthcare data}

\author{
\name{Saya Egashira\textsuperscript{a} and Meng Zhao\textsuperscript{a}\thanks{CONTACT Meng Zhao. Email: mez425@lehigh.edu}}
\affil{\textsuperscript{a}Department of Industrial and Systems Engineering, Lehigh University, 200 West Packer Avenue, Bethlehem, PA 18015, USA}
}

\maketitle

\begin{abstract}
Multi-view clustering has emerged as an important approach for integrating heterogeneous healthcare data and discovering underlying patient subgroups. Tensor decomposition naturally models multidimensional data structures, whereas conventional matrix factorization-based approaches do not explicitly preserve the original feature modes of tensor-valued observations. To integrate structurally heterogeneous data while incorporating hierarchical factorization, we propose a graph-regularized deep tensor decomposition framework for multi-view clustering (GDTD-MVC). GDTD-MVC performs view-specific decomposition and progressively factorizes the participant-mode factors through successive nonnegative factorizations to learn a shared consensus representation. Graph Laplacian regularization preserves local neighborhood structures, while adaptive view weighting accounts for differences in view contributions. An alternating optimization algorithm is developed, and the convergence of its objective values under suitable conditions and its per-iteration computational complexity are analyzed. The proposed method is evaluated through simulation studies and a real-world inflammatory bowel disease multi-omics case study to investigate its clustering performance and representation properties. The simulation results demonstrate the parameter efficiency of tensor feature-mode factorization and the conditional benefits of graph regularization and adaptive view weighting. Overall, the results illustrate the potential of structure-preserving tensor-based representation learning and graph-regularized multi-view integration for analyzing complex multi-view healthcare data.
\end{abstract}


\section{Introduction}\label{sec:Intro}
The growing availability of heterogeneous healthcare data, ranging from electronic health records (EHRs) and medical images to physiological signals and molecular profiles, has created new opportunities for characterizing patient heterogeneity and identifying disease-associated patterns \citep{huang2020fusion,zhao2023robust,zhao2024fedpar}. These data sources provide complementary information about different aspects of patient health, yet differ substantially in their measurement characteristics and statistical distributions \citep{acosta2022multimodal}. For example, EHRs typically comprise heterogeneous clinical variables, including categorical diagnoses, medication records, and continuous laboratory measurements, whereas medical images are represented as high-dimensional spatial arrays and physiological signals as time-dependent sequences \citep{huang2020fusion, rani2025machine}. Similarly, different omics modalities, such as transcriptomics, metagenomics, and metabolomics, capture distinct aspects of biological processes and often exhibit substantial differences in dimensionality, sparsity, and statistical distributions \citep{hasin2017multi}. 

When multiple data modalities are collected from the same patient population, each modality can be treated as a distinct view that provides a complementary representation of the patients. Beyond differences in their statistical characteristics, these views may also exhibit fundamentally different data structures. Some are naturally represented as patient-by-feature matrices, whereas others retain intrinsic multi-way structures involving multiple feature modes. For example, structured EHR data can be organized as patient $\times$ diagnosis arrays \citep{ho2014marble}; species-stratified metagenomic profiles can be organized as patient $\times$ pathway $\times$ species tensors, preserving the relationships among patients, microbial pathways, and contributing species \citep{franzosa2018species}. Such structural heterogeneity motivates representation learning methods that can accommodate both matrix-valued and higher-order tensor-valued observations without discarding their original mode structures.

Multi-view clustering (MVC) has emerged as a promising approach for discovering latent groups by jointly analyzing multiple data views of the same set of individuals without requiring predefined class labels \citep{yang2018multi, chao2021survey}. In general, MVC methods seek to exploit complementary information across views while accounting for view-specific characteristics, often through shared latent representations, consensus structures, or cross-view regularization. This capability is particularly valuable in healthcare applications, where patients with the same clinical diagnosis may differ in their molecular profiles, disease progression, and responses to treatment. By integrating complementary clinical information, MVC can support the identification of patient subgroups that may not be apparent from any single data source. Accordingly, MVC has been applied to patient stratification using multi-omics data, notably to cancer subtyping from gene expression, microRNA expression, and DNA methylation profiles \citep{wang2014similarity, rappoport2018multi}. However, constructing an informative consensus representation remains challenging when views differ substantially in dimensionality and statistical properties, particularly when higher-order dependencies must be preserved during cross-view integration.

Matrix factorization provides a widely used foundation for MVC by mapping high-dimensional observations into lower-dimensional latent spaces. In particular, nonnegative matrix factorization (NMF) and its multi-view extensions jointly learn view-specific basis matrices with shared or aligned latent representations \citep{liu2013multi, ou2016multi, grozavu2022multi}. The nonnegativity constraints yield additive latent representations that can facilitate the interpretation of nonnegative healthcare measurements. However, matrix factorization-based methods generally represent each view as a two-dimensional feature-by-sample matrix. When applied to intrinsically multi-way observations, these matrix-based formulations typically require matricization or feature aggregation before factorization. Although matricization enables the application of conventional matrix factorization, it obscures the identities of the original tensor modes and does not explicitly model their multilinear interactions. It may also produce a feature dimension that scales with the product of multiple mode sizes, increasing the number of parameters required to represent the data.

Tensor decomposition provides a structure-preserving alternative by representing multi-way observations through latent factors associated with their original modes \citep{kolda2009tensor}. For a fixed-rank CP representation, the latent factor matrices scale with the sum of the original mode sizes rather than the product of those sizes, thereby providing a compact representation of higher-order data. Tensor factorization has been applied to healthcare data analysis, including the discovery of latent clinical phenotypes from multidimensional EHR records \citep{ho2014marble, becker2023unsupervised, zhao2024fedpar}. Coupled matrix and tensor factorization further enables the joint analysis of heterogeneous datasets by linking latent factors associated with shared modes, such as the patient mode, while retaining view-specific factors for modality-dependent dimensions \citep{acar2011all}. In a healthcare setting, this coupling allows matrix-valued and tensor-valued views describing the same patients to be connected through a shared patient representation. However, conventional coupled tensor decomposition typically models the shared patient representation through a single factorization layer, limiting its ability to capture progressively refined latent structures. This motivates the incorporation of hierarchical factorization to facilitate more expressive and structured cross-view representation learning.

Deep factorization extends shallow factorization by decomposing an initial latent representation through successive layers, allowing the model to capture progressively refined representations at multiple levels \citep{trigeorgis2014deep}. This approach has been explored in matrix-based MVC, where multilayer architectures are used to learn hierarchical view-specific representations whose final layer is shared across views \citep{zhao2017multi, li2020deep}. However, matrix-based deep MVC methods require each view to be represented as a matrix, preventing them from explicitly preserving the intrinsic multi-way structure of individual views. More recently, deep factorization has been extended to tensor-based MVC \citep{feng2024multi}. Nevertheless, the tensor in that approach is constructed by stacking representations derived from individual views rather than directly decomposing observations with intrinsic higher-order modes. These developments motivate a framework that combines view-specific tensor decomposition with hierarchical factorization of the shared patient representation, thereby preserving the original mode structure of each view while progressively learning a common representation across views.

Developing such a framework raises four methodological challenges. First, heterogeneous views may differ in tensor order and mode dimensionality. The model must therefore accommodate both matrix-valued and higher-order observations while preserving the original mode structure of each view. Second, hierarchical representations learned independently for each view are not necessarily consistent across views. Since all views describe the same set of patients, a common latent representation is needed that integrates complementary information across views while retaining view-specific transformations. Third, reconstruction-based objectives alone do not explicitly enforce the preservation of local patient neighborhoods, which may be important for identifying coherent clusters. Graph regularization has been used to incorporate neighborhood information into latent representation learning \citep{cai2010graph,zhang2018multi}. Finally, different views may contribute unequally to the shared representation because of differences in their dimensionality, statistical characteristics, and relevance to the clustering structure. This motivates adaptive view weighting rather than assigning identical importance to all views \citep{liu2023adaptive}.

To address these challenges, we propose a graph-regularized deep tensor decomposition framework for multi-view clustering, termed GDTD-MVC. Specifically, GDTD-MVC first applies view-specific tensor decomposition to extract mode-specific latent factors that capture its intrinsic structure and then factorizes the resulting sample-mode representation through successive nonnegative layers, whose final-layer representation is shared across views as a consensus embedding. This architecture enables GDTD-MVC to jointly learn view-specific hierarchical transformations and a unified sample representation from both matrix-valued and tensor-valued observations. In addition, view-specific graph Laplacian regularization preserves local neighborhood relationships among samples in the shared latent space, and adaptive view weighting balances the contributions of the views according to their view-dependent objective values. An alternating optimization algorithm is developed to jointly estimate the model parameters.

The remainder of this paper is organized as follows. Section \ref{sec:RelatedWork} reviews the related work on multi-view clustering, matrix factorization, and tensor-based representation learning. Section \ref{sec:Method} presents the proposed GDTD-MVC framework, followed by the optimization algorithm and theoretical analysis in Section \ref{sec:Optimization}. Section \ref{sec:Simulation} presents the simulation design and numerical results. Section \ref{sec:CaseStudy} further examines its application using real-world healthcare data. Finally, Section \ref{sec:Conclusion} summarizes the main findings, discusses the limitations of the proposed framework, and outlines directions for future research.

\section{Related work} \label{sec:RelatedWork}
This section reviews three streams of research relevant to GDTD-MVC: multi-view clustering for healthcare data integration, matrix factorization-based multi-view clustering and hierarchical representation learning, and tensor decomposition-based multi-view learning. The review focuses on the underlying representation and integration mechanisms of existing methods, highlighting their capabilities and limitations in modeling heterogeneous views, capturing higher-order data structures, and supporting applications in healthcare.

\subsection{Multi-view clustering and healthcare data integration}
Multi-view clustering (MVC) aims to identify common latent sample structures from complementary measurements of the same entities \citep{chao2021survey}. Existing MVC approaches employ different mechanisms for integrating information across views, including co-training, multi-kernel learning, graph-based clustering, subspace clustering, and representation learning-based methods \citep{yang2018multi}. These methodological differences determine how individual approaches capture cross-view complementarity, preserve sample relationships, and construct consensus clustering representations. In healthcare applications, such capabilities are particularly relevant to patient stratification, where clinical and molecular measurements may provide complementary but structurally heterogeneous information.

Healthcare applications of MVC have explored different strategies for integrating patient-level relationships across multiple data sources. One common strategy is similarity-network-based integration, in which each view is represented by a patient similarity network and the resulting networks are combined to identify shared clustering structures. For example, \citet{al2022multiview} developed a penalty-based multi-view spectral clustering method that integrates patient similarity networks constructed from individual omics datasets while accommodating common and differential clustering patterns. Neighborhood-embedding-based approaches instead integrate local relationships across views to construct a common low-dimensional representation. Along this line, \citet{mitra2020multi} proposed a method that combines view-specific neighborhood probability distributions to learn a unified embedding for clustering. Although these approaches differ in their integration mechanisms, both enable the analysis of complementary molecular measurements through patient-level relationships rather than explicit factorization of the original feature modes.

The above methods demonstrate how heterogeneous healthcare measurements can be integrated through similarity-based or neighborhood-based representations. However, neither approach explicitly models the intrinsic multi-way structure of individual data sources. This distinction matters when individual healthcare data sources contain meaningful multi-way structures that are not explicitly represented by patient-level similarity or neighborhood relationships. The following subsection reviews matrix factorization-based MVC, focusing on its capabilities for consensus and hierarchical representation learning and its limitations in modeling higher-order observations.

\subsection{Matrix factorization and deep matrix factorization}
Matrix factorization-based MVC methods learn low-dimensional representations from view-specific data matrices while incorporating mechanisms for information sharing across views. Nonnegative matrix factorization (NMF) approximates a nonnegative data matrix using nonnegative factors, yielding additive latent representations \citep{lee2000algorithms, wang2012nonnegative}. In multi-view settings, these representations can be linked through shared factors, consensus constraints, or relationships among view-specific cluster assignments. For example, \citet{liu2013multi} encouraged agreement among view-specific clustering solutions without requiring them to be identical, while \citet{ou2016multi} incorporated view-consistency constraints within a patch alignment framework. Other NMF-based MVC formulations have explored alternative mechanisms for integrating view-specific representations \citep{grozavu2022multi}. These approaches differ in how they enforce cross-view consistency and accommodate view-specific information.

Beyond cross-view consistency, matrix factorization-based MVC methods have incorporated additional mechanisms to account for sample relationships and differences among views. Graph regularization uses view-specific neighborhood structures to encourage nearby samples to have similar latent representations, complementing reconstruction-based objectives that do not explicitly preserve local geometry \citep{zhang2018multi}. Adaptive view weighting addresses a distinct aspect of multi-view learning by allowing different views to contribute unequally rather than imposing uniform weights. For example, \citet{liu2023adaptive} developed a weighted multi-view NMF method that learns both view-specific weights and observation-specific reconstruction weights. While graph regularization incorporates sample relationships, adaptive weighting adjusts the relative contributions of views according to the weighting formulation. In particular, learned view weights do not necessarily measure the clustering informativeness of individual views.

Deep matrix factorization extends shallow formulations by successively decomposing latent factors to construct multilayer structures. \citet{trigeorgis2014deep} introduced deep semi-NMF, demonstrating how successive matrix factorization can be used to learn hierarchical latent representations. This principle has subsequently been incorporated into multi-view clustering. For example, \citet{zhao2017multi} incorporated hierarchical view-specific factors, a shared final-layer representation, and graph information into the MVC framework. Similarly, the multi-view deep graph-regularized NMF method (MvDGNMF) combined multilayer nonnegative factorization, Laplacian regularization, and consensus learning within a unified framework \citep{li2020deep}. These studies demonstrate how hierarchical factorization can be combined with cross-view consensus learning and geometric regularization within matrix-based frameworks, while differing in their factorization structures and mechanisms for incorporating shared and view-specific information.

Despite these capabilities, the underlying observations in conventional matrix factorization-based MVC are represented as two-dimensional matrices. Higher-order observations can be matricized without discarding their entries, but conventional matrix factorization of the resulting matrices does not explicitly learn separate factors for each original tensor mode. Likewise, introducing additional factorization layers does not impose the multilinear factor structure associated with the original modes. This distinction motivates examining tensor decomposition-based approaches, which explicitly represent mode-specific factors and can couple multiple views through shared sample modes.

\subsection{Tensor decomposition-based multi-view learning}
Tensor decomposition extends matrix factorization to higher-order data by representing observations through latent factors associated with each tensor mode. Among classical approaches, canonical polyadic (CP) decomposition approximates a tensor as a sum of rank-one components, whereas Tucker decomposition uses a core tensor and mode-specific factor matrices to characterize multilinear relationships \citep{kolda2009tensor}. In healthcare applications, tensor representations can capture distinct structures. Unlike conventional matrix factorization applied to matricized observations, these decompositions explicitly parameterize the original tensor modes, allowing their latent structures to be represented separately.


Coupled tensor factorization extends this capability to multiple datasets that share one or more modes \citep{yilmaz2011generalised,sorensen2015coupled,lahat2015multimodal}. By sharing or aligning factors associated with common modes, coupled formulations can learn representations across multiple views while retaining separate factors for view-specific dimensions \citep{acar2011all,schenker2020flexible}. Notably, \citet{acar2011all} developed a coupled matrix- and tensor-factorization framework that jointly analyzes datasets of different orders through shared latent factors. Thus, coupled tensor factorization supports both integrating heterogeneous matrix- and tensor-valued data and learning shared sample-mode factors. However, conventional shallow coupled formulations do not inherently incorporate hierarchical factorization of the shared sample representation or graph regularization based on view-specific neighborhood structures.

Another line of tensor-based MVC constructs higher-order tensors from representations obtained separately from individual views rather than directly decomposing intrinsically higher-order observations. For example, \citet{zhang2015low} stacked view-specific subspace representation matrices into a tensor and imposed a low-rank constraint to capture cross-view relationships. In a different setting, \citet{feng2024federated} constructed a tensor from view-specific cluster assignments in a federated MVC setting. These approaches exploit tensor structure to model relationships among views, but the resulting tensor modes arise from the construction of intermediate representations rather than necessarily corresponding to the intrinsic modes of the original observations. This distinction separates tensor-based integration of learned representations from the direct factorization of heterogeneous higher-order data sources.

Recent studies have further introduced deep tensor factorization into multi-view clustering. In particular, \citet{feng2024multi} proposed multi-view clustering based on deep nonnegative tensor factorization (MVC-DNTF), which first constructs a view-specific anchor graph for each view and then stacks these graphs into a third-order anchor graph tensor, with its modes corresponding to samples, anchors, and views. The resulting tensor is subsequently factorized through multiple layers using the tensor t-product to learn deep cluster-indicator representations. While MVC-DNTF effectively exploits cross-view relationships through deep factorization of the constructed anchor graph tensor, it does not explicitly decompose the intrinsic feature modes of individual data views. 

Taken together, the existing literature has provided complementary approaches for heterogeneous multi-view representation learning. Tensor decomposition explicitly represents intrinsic tensor modes, coupled tensor factorization enables information sharing across heterogeneous data sources, and deep tensor-based MVC introduces hierarchical representations for capturing cross-view dependencies. Building on these developments, GDTD-MVC integrates hierarchical factorization to progressively learn latent representations associated with the shared sample mode, and graph-regularized consensus learning with adaptive view weighting to jointly capture local sample relationships and cross-view information.

\section{Proposed GDTD-MVC framework}\label{sec:Method}
In this section, we introduce the proposed graph-regularized deep tensor decomposition for multi-view clustering (GDTD-MVC) framework to obtain a common participant representation from heterogeneous healthcare views. GDTD-MVC has three main components: (1) a view-specific decomposition that preserves the original feature modes, (2) a hierarchical factorization linked through a shared participant embedding, and (3) a geometry-preserving graph regularization with adaptive weights from individual views. Unlike a formulation that stacks all assays into a single tensor, GDTD-MVC allows different views to have different orders and feature dimensions.

\subsection{Problem formulation}
We consider the integration of $V$ heterogeneous data views describing the same $N$ participants, with each view capturing complementary information from a distinct measurement source. The objective is to learn a shared representation for unsupervised clustering while preserving the structural characteristics of individual views. Let $v\in\{1,\ldots,V\}$ index views and $n\in\{1,\ldots,N\}$ index participants. In a general third-order setting, view $v$ is represented by a nonnegative tensor $\mathcal{X}^{(v)}\in\mathbb{R}_+^{I_v\times J_v\times N}$, where $I_v$ and $J_v$ denote view-specific feature modes. The dimensions of the feature modes need not agree across views. The framework also accommodates matrix-valued views $\mathbf{X}^{(v)}\in\mathbb{R}_+^{I_v\times N}$, allowing data sources with different tensor orders and feature dimensions to be integrated without introducing artificial feature modes. All views are aligned by participants.

To capture the underlying low-rank structure of each tensor-valued view, we employ a rank-$R$ nonnegative canonical polyadic (CP) decomposition as follows: 
\begin{equation}\label{eq:cp}
    \mathcal{X}^{(v)} \approx \widehat{\mathcal{X}}^{(v)} = [\![\mathbf{B}^{(v)}, \mathbf{C}^{(v)}, \mathbf{A}^{(v)} ]\!] = \sum_{r=1}^{R} b_r^{(v)} \circ c_{r}^{(v)} \circ a_{r}^{(v)},
\end{equation}
where $\mathbf{B}^{(v)}\in\mathbb{R}_+^{I_v\times R}$ and $\mathbf{C}^{(v)}\in\mathbb{R}_+^{J_v\times R}$ capture patterns along the two view-specific modes, and $\mathbf{A}^{(v)}\in\mathbb{R}_+^{N\times R}$ contains participant-mode coefficients. The symbol $\circ$ is the vector outer product. For a matrix view, the corresponding approximation turns into $\mathbf{X}^{(v)}\approx \widehat{\boldsymbol{X}}^{(v)} =\mathbf{B}^{(v)}\mathbf{A}^{(v)\top}$, without a $\mathbf{C}^{(v)}$ factor. 

\subsection{Deep tensor factorization}
To capture hierarchical latent structure in the participant representation, we impose a deep nonnegative factorization on the participant-mode factor $\mathbf{A}^{(v)}$ as follows:
\begin{equation}\label{eq:deep}
\mathbf{A}^{(v)\top}=\mathbf{\Phi}^{(v)}\mathbf{H},\qquad
\mathbf{\Phi}^{(v)} = \mathbf{Z}_1^{(v)}\mathbf{Z}_2^{(v)}\cdots \mathbf{Z}_M^{(v)},
\end{equation}
where $M\geq1$ is the number of factorization layers, $p_m$ denotes the latent dimension at layer $m$, and $\mathbf{Z}_m^{(v)}\in\mathbb{R}_+^{p_{m-1}\times p_m}$ for $m=1,\ldots,M$, with $p_0=R$. Each $\mathbf{Z}_m^{(v)}$ define successive view-specific transformations of the latent factors, while $\mathbf{H}\in\mathbb{R}_+^{p_M\times N}$ represents the shared embedding across all views. Through the multilayer structure, this model parameterizes participant-level representations at different latent dimensions and jointly learns their common representation for clustering. Hence, $\mathbf{A}^{(v)} = \mathbf{H}^\top\mathbf{\Phi}^{(v)\top}$ and the CP approximation becomes:
\begin{equation}\label{eq:combinedcp}
    \mathcal{X}^{(v)} \approx \widehat{\mathcal{X}}^{(v)} = [\![ \mathbf{B}^{(v)}, \mathbf{C}^{(v)}, \mathbf{H}^\top \mathbf{\Phi}^{(v)\top}]\!].
\end{equation}

The hierarchy can be interpreted as successive nonnegative mappings in latent spaces. Although the product of nonnegative factor matrices can be expressed as a single nonnegative matrix, the multilayer parameterization introduces intermediate structures that may influence optimization and representation learning. Therefore, the potential benefits of hierarchical factorization are evaluated empirically through comparisons with shallow tensor decomposition. The shallow shared-factor baseline is defined by $\mathbf{A}^{(v)\top}=\mathbf{H}$ with $\mathbf{H}\in\mathbb{R}_+^{R\times N}$; this is a separate model specification, conventionally denoted $M=0$ in the experiments.

\subsection{Graph regularization and adaptive view weighting}\label{sec:graph}
To preserve local neighborhood relationships within each view, we incorporate graph Laplacian regularization into the shared consensus representation $\mathbf{H}$. Specifically, a view-specific similarity graph is constructed to characterize relationships among participants based on their observed measurements. For each view, a symmetric adjacency matrix $\mathbf{W}^{(v)}\in\mathbb{R}_+^{N\times N}$ with zero diagonal is constructed. Then, the corresponding degree matrix and unnormalized graph Laplacian are defined as $\mathbf{D}^{(v)}=\operatorname{diag}(\mathbf{W}^{(v)}\mathbf 1_N)$ and $\mathbf{L}^{(v)}= \mathbf{D}^{(v)}-\mathbf{W}^{(v)}$, respectively \citep{liu2017regularized}. Last, the geometry-preserving penalty on the shared latent representation $\mathbf{H}$ is constructed as: 
\begin{equation}\label{eq:regularizer}
    \operatorname{tr}\!\left(\mathbf{H} \mathbf{L}^{(v)} \mathbf{H}^{\top}\right)
    = \frac{1}{2} \sum_{i,j=1}^N W_{ij}^{(v)} \lVert h_i - h_j \rVert_2^2,
\end{equation}
where $h_i$ denotes the $i$-th column of $\mathbf{H}$. This term penalizes large variations between latent representations of samples that are close in view $v$, thereby enforcing local smoothness of $\mathbf{H}$ with respect to the underlying data geometry.

Considering that each view can contribute differently, we also introduce nonnegative view weights $\alpha^{(v)}$ satisfying $\sum_{v=1}^{V} \alpha ^{(v)} = 1$ and use an exponent $\gamma > 1$ to avoid the winner-take-all behavior of minimizing a linear weighted sum over the simplex. A previous multi-view clustering work with adaptive weights has shown how this $\gamma$ controls weight distribution: weights become equal as $\gamma \rightarrow \infty$, whereas a single highest-quality view dominates as $\gamma \rightarrow 1$ \citep{zhao2017multi}.

\subsection{Objective function of GDTD-MVC}
Let $R^{(v)}$ denote the squared Frobenius reconstruction error associated with view $v$; we have the following equation defined separately for tensor-valued and matrix-valued observations: 
\begin{equation}\label{eq:reconloss}
R^{(v)} = \begin{cases} \lVert \mathcal{X}^{(v)} - [\![ \mathbf{B}^{(v)}, \mathbf{C}^{(v)}, \mathbf{H}^\top \mathbf{\Phi}^{(v)\top}]\!] \rVert_F^2,
&\text{for tensor-valued views}, \\
\lVert \mathbf{X}^{(v)} -  \mathbf{B}^{(v)}(\mathbf{\Phi}^{(v)}\mathbf{H})\rVert_F^2,
&\text{for matrix-valued views}.
\end{cases}
\end{equation}
The proposed GDTD-MVC model jointly estimates variables by solving the following objective function: 
\begin{equation}\label{eq:objective}
\begin{aligned}
\min_{\{\mathbf{B}^{(v)}, \mathbf{C}^{(v)}, \mathbf{Z}_m^{(v)}, \mathbf{H}, \alpha^{(v)}\}} \quad
& \sum_{v=1}^{V}(\alpha^{(v)})^\gamma\left[
R^{(v)} +\beta\operatorname{tr}\!\left(\mathbf{H} \mathbf{L}^{(v)}\mathbf{H}^\top\right)
\right]\\
\text{subject to}\quad
&\mathbf{B}^{(v)}\geq0,\quad
\mathbf{C}^{(v)}\geq0,\quad
\mathbf{Z}_m^{(v)}\geq0, \quad 
\mathbf{H}\geq0, \\
&\alpha ^{(v)} \geq 0, \quad \sum_{v=1}^{V} \alpha ^{(v)} = 1,
\end{aligned}
\end{equation}
where $\beta\geq0$ controls the contribution of view-specific graph smoothness, and both the data reconstruction and the graph penalty are weighted by $(\alpha^{(v)})^\gamma$ in the formulation. The constraint on $\mathbf{C}^{(v)}$ applies only to tensor-valued views. 

After optimization, we represent each participant $n$ by the corresponding column $h_n$ of the shared embedding $\mathbf{H}$ and apply $k$-means clustering to $\{h_n\}_{n=1}^{N}$ to obtain a consensus clustering across views. The resulting clusters characterize latent data structures and are unsupervised; therefore, their clinical significance needs to be evaluated using independent biological or clinical validation. 

\section{Optimization}\label{sec:Optimization}
To solve the optimization problem in Eq. \eqref{eq:objective}, an alternating optimization scheme is employed by iteratively updating the feature-mode factors $\mathbf{B}^{(v)}$ and $\mathbf{C}^{(v)}$, the view-specific hierarchy $\mathbf{Z}_m^{(v)}$, the shared representation $\mathbf{H}$, and the view weights $\alpha^{(v)}$ while fixing the remaining variables. 

\subsection{Updates for factor matrices}
For each tensor view, the CP approximation in \eqref{eq:cp} can be written in a matricized form \citep{kolda2009tensor}. For instance, let $\mathbf{X}_{(3)}^{(v)} \in \mathbb{R}_+^{N \times I_v J_v}$ denote its mode-3 unfolding and $\odot$ is the Khatri--Rao product, we have: 
\begin{equation}
\mathbf{X}_{(3)}^{(v)}
\approx
\mathbf{H}^{\top}
\boldsymbol{\Phi}^{(v)\top}
(\mathbf{C}^{(v)} \odot \mathbf{B}^{(v)})^{\top}.
\label{eq:mode3_unfolding}
\end{equation}

With the matricization form, the original tensor-based objective decouples into a sequence of matrix-valued subproblems, each involving only one factor matrix while the other factors are fixed. Thus, each variable can be updated by solving a regularized nonnegative least-squares problem derived from the corresponding $\text{mode-}n$ unfolding.

Only the reconstruction error $R^{(v)}$ in Eq.~\eqref{eq:reconloss} depends on the view-specific factors $\mathbf{B}^{(v)}$, $\mathbf{C}^{(v)}$, and $\mathbf{Z}_m^{(v)}$, and its weight $(\alpha^{(v)})^\gamma$ is fixed while these factors are updated. Because a positive constant factor does not change the multiplicative updates below, we omit this weight from the corresponding subproblems and gradients; if $\alpha^{(v)}=0$, the objective does not depend on these factors. For each view, we write the Gram matrix of the feature factors as
\begin{equation}\label{eq:gram}
\mathbf{G}^{(v)} = \begin{cases}
(\mathbf{C}^{(v)\top}\mathbf{C}^{(v)}) * (\mathbf{B}^{(v)\top}\mathbf{B}^{(v)}), & \text{for tensor-valued views}, \\
\mathbf{B}^{(v)\top}\mathbf{B}^{(v)}, & \text{for matrix-valued views},
\end{cases}
\end{equation}
where the operator $*$ denotes the Hadamard product. For a tensor-valued view, $\mathbf{G}^{(v)}=(\mathbf{C}^{(v)}\odot\mathbf{B}^{(v)})^\top(\mathbf{C}^{(v)}\odot\mathbf{B}^{(v)})$. In the updates below, juxtaposition denotes ordinary matrix multiplication, and the fraction denotes element-wise division.

\textbf{Update for $\mathbf{B}^{(v)}$ and $\mathbf{C}^{(v)}$}. The feature factors $\mathbf{B}^{(v)}$ and $\mathbf{C}^{(v)}$ of a tensor view can be updated by the familiar nonnegative CP rules as follows:
\begin{equation}\label{eq:subBC_update}
\begin{aligned}
\mathbf{B}^{(v)} &\gets \mathbf{B}^{(v)} *
\frac{\mathbf{X}_{(1)}^{(v)} (\mathbf{A}^{(v)} \odot \mathbf{C}^{(v)})}
{\mathbf{B}^{(v)} \big[ (\mathbf{A}^{(v)\top} \mathbf{A}^{(v)}) * (\mathbf{C}^{(v)\top} \mathbf{C}^{(v)}) \big]}, \\[6pt]
\mathbf{C}^{(v)} &\gets \mathbf{C}^{(v)} *
\frac{\mathbf{X}_{(2)}^{(v)} (\mathbf{A}^{(v)} \odot \mathbf{B}^{(v)})}
{\mathbf{C}^{(v)} \big[ (\mathbf{A}^{(v)\top} \mathbf{A}^{(v)}) * (\mathbf{B}^{(v)\top} \mathbf{B}^{(v)}) \big] },
\end{aligned}
\end{equation}
where $\mathbf{X}_{(1)}^{(v)}$ and $\mathbf{X}_{(2)}^{(v)}$ are the mode-1 and mode-2 unfoldings and $\mathbf{A}^{(v)\top}=\mathbf{\Phi}^{(v)}\mathbf{H}$. For a matrix-valued view, $\mathbf{C}^{(v)}$ is absent and $\mathbf{B}^{(v)}$ is updated by the corresponding nonnegative matrix factorization rule:
\begin{equation}\label{eq:subB_matrix}
\mathbf{B}^{(v)} \gets \mathbf{B}^{(v)} * \frac{\mathbf{X}^{(v)}\mathbf{A}^{(v)}}{\mathbf{B}^{(v)}\mathbf{A}^{(v)\top}\mathbf{A}^{(v)}}.
\end{equation}
In the implementation, the denominators in the multiplicative factor updates are bounded below by the smallest positive normalized floating-point number.

\textbf{Update for $\{\mathbf{Z}_m ^{(v)}\}_{m=1}^{M}$}. For $m=1,\ldots,M$, define $\mathbf{\Phi}_m^{(v)} := \mathbf{Z}_1^{(v)}\cdots \mathbf{Z}_{m-1}^{(v)}$, with $\mathbf{\Phi}_1^{(v)}=\mathbf{I}_R$, and $\mathbf{H}_m^{(v)} := \mathbf{Z}_{m+1}^{(v)} \cdots \mathbf{Z}_M^{(v)} \mathbf{H}$, with $\mathbf{H}_M^{(v)}=\mathbf{H}$. Then we have $\mathbf{A}^{(v)\top} = \mathbf{\Phi}_m^{(v)}\mathbf{Z}_m^{(v)} \mathbf{H}_m^{(v)}$.
Taking the gradient of $R^{(v)}$ with respect to $\mathbf{Z}_m^{(v)}$ gives us:
\begin{equation}\label{eq:subZm_grad}
    \begin{aligned}
        \nabla_{\mathbf{Z}_m^{(v)}} R^{(v)} = 2 \bigl( & - \mathbf{\Phi}_m^{(v)\top} ( \mathbf{C}^{(v)} \odot \mathbf{B}^{(v)} )^\top \mathbf{X}_{(3)}^{(v)\top} \mathbf{H}_m^{(v)\top} \\
                                               & + \mathbf{\Phi}_m^{(v)\top} \mathbf{G}^{(v)} \mathbf{\Phi}_m^{(v)} \mathbf{Z}_m^{(v)} \mathbf{H}_m^{(v)} \mathbf{H}_m^{(v)\top} \bigr).
    \end{aligned}
\end{equation}

The Lee--Seung style update is obtained by splitting the gradient into its positive and negative parts \citep{lee2000algorithms}. By following this construction, we obtain the multiplicative update formula:
\begin{equation}\label{eq:subZm_update}
    \mathbf{Z}_m^{(v)} \gets \mathbf{Z}_m^{(v)} * \frac{\mathbf{\Phi}_m^{(v)\top} ( \mathbf{C}^{(v)} \odot \mathbf{B}^{(v)} )^\top \mathbf{X}_{(3)}^{(v)\top} \mathbf{H}_m^{(v)\top}}{\mathbf{\Phi}_m^{(v)\top} \mathbf{G}^{(v)} \mathbf{\Phi}_m^{(v)} \mathbf{Z}_m^{(v)} \mathbf{H}_m^{(v)} \mathbf{H}_m^{(v)\top}}.
\end{equation}

\textbf{Update for $\mathbf{H}$}. Once we update the view-specific factors $\{\mathbf{Z}_m^{(v)}\}_{m=1}^{M}$, we update the shared factor $\mathbf{H}$ with graph regularization. With $\mathbf{\Phi}^{(v)} = \mathbf{Z}_1^{(v)}\cdots \mathbf{Z}_M^{(v)}$ as in Eq.~\eqref{eq:deep}, we fix all variables except $\mathbf{H}$. Ignoring constants gives us the following subproblem:
\begin{equation}\label{eq:subHM}
    \min_{\mathbf{H} \ge 0} \ \sum_{v=1}^{V} (\alpha^{(v)})^{\gamma} \Big( \lVert \mathbf{X}_{(3)}^{(v)} - (\mathbf{\Phi}^{(v)} \mathbf{H})^\top (\mathbf{C}^{(v)} \odot \mathbf{B}^{(v)})^\top \rVert_F^2 + \beta \operatorname{tr}(\mathbf{H} \mathbf{L}^{(v)} \mathbf{H}^\top) \Big).
\end{equation}

To solve Eq.~\eqref{eq:subHM}, we follow the multiplicative update for graph-regularized nonnegative matrix factorization of \citet{cai2010graph}; its descent for the simultaneous update of all entries of $\mathbf{H}$ is shown in Proposition~\ref{prop:monotone}. Taking the gradient of this objective function with respect to $\mathbf{H}$ gives us:
\begin{equation}\label{eq:subHM_grad}
    \begin{aligned}
        \nabla_{\mathbf{H}} = 2 \sum_{v=1}^{V} (\alpha^{(v)})^{\gamma} & \Big( - \mathbf{\Phi}^{(v)\top} ( \mathbf{C}^{(v)} \odot \mathbf{B}^{(v)} )^\top \mathbf{X}_{(3)}^{(v)\top} \\
                                                                 & \quad + \mathbf{\Phi}^{(v)\top} \mathbf{G}^{(v)} \mathbf{\Phi}^{(v)} \mathbf{H}
                                                                 + \beta\, \mathbf{H} \underbrace{(\mathbf{D}^{(v)} - \mathbf{W}^{(v)})}_{\mathbf{L}^{(v)}} \Big).
    \end{aligned}
\end{equation}

Splitting this gradient into its positive and negative parts, with the contributions of $\mathbf{D}^{(v)}$ and $\mathbf{W}^{(v)}$ assigned to the denominator and the numerator, respectively, we obtain the multiplicative update formula:
\begin{equation}\label{eq:subHM_update}
    \mathbf{H} \gets \mathbf{H} * \frac{
    \sum_{v=1}^{V} (\alpha^{(v)})^{\gamma}  \Big( \mathbf{\Phi}^{(v)\top} ( \mathbf{C}^{(v)} \odot \mathbf{B}^{(v)} )^\top \mathbf{X}_{(3)}^{(v)\top} + \beta \mathbf{H} \mathbf{W}^{(v)} \Big)
    }{
    \sum_{v=1}^{V} (\alpha^{(v)})^{\gamma} \Big( \mathbf{\Phi}^{(v)\top} \mathbf{G}^{(v)} \mathbf{\Phi}^{(v)} \mathbf{H} + \beta\, \mathbf{H} \mathbf{D}^{(v)} \Big)
    }.
\end{equation}
For a matrix-valued view, Eqs.~\eqref{eq:subZm_grad}--\eqref{eq:subHM_update} hold with $\mathbf{C}^{(v)} \odot \mathbf{B}^{(v)}$ and $\mathbf{X}_{(3)}^{(v)\top}$ replaced by $\mathbf{B}^{(v)}$ and $\mathbf{X}^{(v)}$, respectively, and with $\mathbf{G}^{(v)}$ given by Eq.~\eqref{eq:gram}.

\subsection{Update for view weights}

Define the cost of view $v$ as
\begin{equation}\label{eq:view_cost}
    \hat{R}^{(v)} := R^{(v)} + \beta \operatorname{tr}\left(\mathbf{H}\mathbf{L}^{(v)}\mathbf{H}^{\top}\right),
\end{equation}
where $R^{(v)}$ is the reconstruction error in Eq.~\eqref{eq:reconloss} evaluated at the current factors.

Fixing all variables except the weight vector $\alpha := (\alpha^{(1)}, \dots, \alpha^{(V)})$, we obtain the following subproblem:
\begin{equation}\label{eq:subalph}
    \min_{\alpha^{(v)} \geq 0} \quad
    \sum_{u=1}^{V} (\alpha^{(u)})^{\gamma}\hat{R}^{(u)}
    \qquad \text{subject to} \quad
    \sum_{u=1}^{V}\alpha^{(u)} = 1.
\end{equation}

For $\gamma>1$ and $\hat{R}^{(v)}>0$ for all views, the objective in Eq.~\eqref{eq:subalph} is strictly convex. Applying the first-order optimality condition $\gamma(\alpha^{(v)})^{\gamma-1}\hat{R}^{(v)}-\lambda=0$, where $\lambda$ is the Lagrange multiplier associated with the simplex constraint, and enforcing $\sum_{v=1}^{V}\alpha^{(v)}=1$ yield the update rule:
\begin{equation}\label{eq:subalph_update}
    \alpha^{(v)} \gets
    \frac{(\hat{R}^{(v)})^{\frac{1}{1-\gamma}}}
    {\sum_{u=1}^{V}(\hat{R}^{(u)})^{\frac{1}{1-\gamma}}}.
\end{equation}
This solution is strictly positive and satisfies the KKT conditions, and is therefore the unique global minimizer of Eq.~\eqref{eq:subalph}.

\subsection{Overall algorithm}

Algorithm~\ref{alg:GDTD-MVC} summarizes the optimization procedure for third-order tensor-valued views. For matrix-valued views, the corresponding updates are obtained using Eq.~\eqref{eq:subB_matrix} and the substitutions described in Section~\ref{sec:Optimization}.

\begin{algorithm}[H]
    \caption{Graph-regularized deep tensor decomposition for multi-view clustering (GDTD-MVC)}
    \label{alg:GDTD-MVC}

    \textbf{Input:}
    $\{\mathcal{X}^{(v)}\}_{v=1}^V$: multi-view tensor data; \\
    $\beta$: graph regularization parameter;\\
    $\gamma$: view-weight exponent; \\
    $M$: number of factorization layers;\\
    $\textit{Tol}$: convergence tolerance.

    \textbf{Initialize:}
    $\{\mathbf{B}^{(v)},\, \mathbf{C}^{(v)}\}_{v=1}^V$,
    $\{\mathbf{Z}_m^{(v)}\}_{v=1,m=1}^{V,M},\, \mathbf{H}$,
    $\{\alpha^{(v)}\}_{v=1}^V$;\\
    Set $\mathbf{A} ^{(v)\top} = (\prod_{m=1}^{M} \mathbf{Z}_m ^{(v)}) \mathbf{H}$.

    \begin{algorithmic}[1]

        \While{not converged}

        \For{$v = 1$ \textbf{to} $V$}

        \State Update $\mathbf{B}^{(v)}$ and $\mathbf{C}^{(v)}$ using Eq.~\eqref{eq:subBC_update}

        \For{$m = 1$ \textbf{to} $M$}
        \State Update deep factor $\mathbf{Z}_m ^{(v)}$ using Eq.~\eqref{eq:subZm_update}
        \EndFor

        \EndFor

        \State Update $\mathbf{H}$ using Eq.~\eqref{eq:subHM_update}

        \State Reconstruct $\mathbf{A} ^{(v)\top} \gets (\prod_{m=1}^{M} \mathbf{Z}_m ^{(v)}) \mathbf{H}$

        \State Update view weights $\{\alpha^{(v)}\}$ using Eq.~\eqref{eq:subalph_update}

        \EndWhile

        \State \textbf{return} $\mathbf{H}$ and $\{\alpha^{(v)}\}_{v=1}^V$.

    \end{algorithmic}
\end{algorithm}

\section{Simulation study}\label{sec:Simulation}

The simulation study evaluates the clustering and reconstruction performance of GDTD-MVC and examines the roles of its individual components. We construct two paired scenarios that share the same interleaved two-moons geometry but differ in the magnitude of the structured nuisance component in one view. We first compare GDTD-MVC with an existing deep matrix factorization-based multi-view clustering method and investigate the effect of factorization depth. We then examine the individual contributions of the sample-factor decomposition, graph regularization, adaptive view weighting, and tensor feature structure through ablation experiments.

\subsection{Synthetic data construction}\label{sec:sim-design}
Each scenario consists of $N=400$ samples equally divided between two interleaved groups, each containing 200 samples. We use the two-moons configuration to introduce a nonlinear cluster geometry that simple linear separation cannot adequately capture in the original two-dimensional latent space. For each sample $n$, let $y_n\in\{1,2\}$ denote its group membership, and draw an angular coordinate $\theta_n\sim\mathcal U(0,\pi)$ and a perturbation vector $\boldsymbol\epsilon_n\sim\mathcal U([-0.15,0.15]^2)$ independently. The latent coordinates are:
\begin{equation}
s_n=\begin{cases}
(1.25+\cos\theta_n,\;0.75+\sin\theta_n)^{\top}+\boldsymbol\epsilon_n,&y_n=1,\\
(2.25-\cos\theta_n,\;1.25-\sin\theta_n)^{\top}+\boldsymbol\epsilon_n,&y_n=2.
\end{cases}
\label{eq:sim-moons}
\end{equation}

The second moon is constructed as a reflected and translated counterpart of the first, with a shift of $(1, 0.5)$, producing the characteristic interleaved two-moons geometry. The offsets are chosen so that every coordinate is at least $0.10$; the latent coordinates are therefore positive by construction, and their perturbed versions serve as the nonnegative sample coefficients of the signal in Eq.~\eqref{eq:sim-signal}. The three views are nonnegative tensors $\mathcal X^{(v)}\in\mathbb R_+^{I_v\times J_v\times N}$ with $(I_1,J_1)=(20,15)$, $(I_2,J_2)=(15,10)$, and $(I_3,J_3)=(10,10)$. Entry $\mathcal X_{ijn}^{(v)}$ is the value of sample $n$ at position $(i,j)$ of the $I_v\times J_v$ feature array of view $v$; the two feature axes are abstract and carry no clinical or temporal meaning. Each view is generated as the sum of three components:
\begin{equation}
\mathcal X^{(v)}=\mathcal S^{(v)}+c_v\,\mathcal D^{(v)}+\mathcal E^{(v)},
\quad (c_1,c_2,c_3)=(1,1,\rho),
\label{eq:sim-views}
\end{equation}
where $\mathcal S^{(v)}$ carries the group structure, $\mathcal D^{(v)}$ is structured nuisance unrelated to the groups, and $\mathcal E^{(v)}$ is entrywise observation noise. The multiplier $\rho$ changes only the nuisance in view 3 and defines the two scenarios. All random quantities below are drawn from nonnegative distributions, ensuring that the resulting observations satisfy the nonnegativity constraint required by the factorization models. Gamma parameters denote the shape and scale. The signal is a rank-two CP tensor whose sample coefficients are perturbed versions of the latent coordinates:
\begin{equation}
\mathcal S_{ijn}^{(v)}=\sum_{r=1}^{2}B_{ir}^{(v)}C_{jr}^{(v)}a_{nr}^{(v)},
\quad a_{nr}^{(v)}=u_{nr}^{(v)}s_{nr},\quad u_{nr}^{(v)}\sim\mathcal U(0.95,1.05).
\label{eq:sim-signal}
\end{equation}
Each column pair of $\mathbf{B}^{(v)}\in\mathbb R_+^{I_v\times2}$ and $\mathbf{C}^{(v)}\in\mathbb R_+^{J_v\times2}$ defines one feature pattern, and $a_{nr}^{(v)}$ determines how strongly sample $n$ expresses it. Entries of $\mathbf{B}^{(v)}$ and $\mathbf{C}^{(v)}$ are drawn from $\operatorname{Gamma}(2,1)$, set to zero independently with probability $0.2$ so that the patterns are partially sparse, and normalized to unit Euclidean norm within each column. The factor $u_{nr}^{(v)}$ perturbs each coefficient by at most $\pm5\%$, independently for each view, so that the views measure the same latent positions with slight view-specific distortion rather than as exact copies. The nuisance is constructed from two CP components whose sample coefficients are unrelated to the groups:
\begin{equation}
\mathcal D_{ijn}^{(v)}=\eta_v\sum_{r=1}^{2}\widetilde B_{ir}^{(v)}\widetilde C_{jr}^{(v)}g_{nr}^{(v)},
\quad g_{nr}^{(v)}\sim\operatorname{Gamma}(2,0.5).
\label{eq:sim-nuisance}
\end{equation}
The sample coefficients $g_{nr}^{(v)}$ are drawn independently of $s_n$ and $y_n$. We set $(\eta_1, \eta_2, \eta_3)=(0, 0.05, 0.1)$. Each nuisance component induces coordinated variation across multiple features independently of group membership. Such structured variation provides a simplified representation of potential confounding effects in multi-omics data, including technical batch effects and other sources of sample-level heterogeneity unrelated to the target clustering structure. The factors $\mathbf{\widetilde B}^{(v)}$ and $\mathbf{\widetilde C}^{(v)}$ are generated like $\mathbf{B}^{(v)}$ and $\mathbf{C}^{(v)}$ but without zeros. The scale $\eta_v$ sets the amount of nuisance. In contrast to the nuisance, the noise is independent across entries:
\begin{equation}
\mathcal E_{ijn}^{(v)}=\nu_v\mu_v\,\xi_{ijn}^{(v)},
\quad \xi_{ijn}^{(v)}\sim\operatorname{Gamma}(2,0.5),
\quad (\nu_1,\nu_2,\nu_3)=(0.05,0.1,0.15),
\label{eq:sim-noise}
\end{equation}
where $\mu_v$ is the mean entry of $\mathcal S^{(v)}+\mathcal D^{(v)}$ in Scenario~1 and $\nu_v$ sets the noise level relative to this mean. Scenario~1 uses $\rho=1$, and Scenario~2 uses $\rho=20$, which amplifies the nuisance in view 3 twentyfold. All random draws, including the noise realization, are shared between the scenarios. Consequently, the two scenarios differ only in the amount of group-unrelated variation in view 3. 

\subsection{Comparison and evaluation}\label{sec:sim-protocol}

We compare the proposed GDTD-MVC framework with MVC-DMF-PA \citep{zhang2021multi}, a deep matrix factorization-based method for multi-view clustering. Although both methods use hierarchical factorization, they differ in how the input data are represented and factorized. GDTD-MVC preserves the tensor structure of each view and incorporates a hierarchical decomposition of its sample-mode factor matrix, whereas MVC-DMF-PA directly applies deep matrix factorization to the matricized observations. Ablation experiments further examine the effects of the sample-factor decomposition and the preservation of tensor feature structure. Each view is scaled by its Frobenius norm before model fitting. GDTD-MVC uses these scaled inputs directly, while MVC-DMF-PA additionally applies the samplewise $L_2$ normalization of its implementation. Reconstructions are mapped back to the original data units before computing reconstruction errors. For both methods, layer widths follow one of two common rules:
\begin{equation}
p_m=(M-m+1)d\quad\text{or}\quad p_m=2^{M-m}d,
\quad 1\le m\le M,
\label{eq:sim-widths}
\end{equation}
where the final width is $d=R$ for GDTD-MVC and $d=K=2$ for MVC-DMF-PA. Duplicate width sequences are evaluated once. For GDTD-MVC, the hyperparameter search considers all combinations of $R\in\{2,4,6\}$, $M\in\{1,2,3\}$, $\beta\in\{0,0.01,0.1,1,10,100\}$, and $\gamma\in\{2,5,10,20,50\}$. For MVC-DMF-PA, we consider $M\in\{1,2,3\}$ and $\lambda\in\{0.001,0.005,0.01,0.05,0.1,0.5,1,5,10\}$. Each configuration is fitted with five random initializations and a maximum of 300 outer iterations. After the second iteration, optimization stops when the relative objective change $|f_t-f_{t-1}|/|f_{t-1}|$ is below $10^{-6}$, where $f_t$ denotes the objective value of the corresponding method at iteration $t$. GDTD-MVC uses a symmetrized 10-nearest-neighbor graph with self-tuning affinities based on the distance to each sample's tenth neighbor.  

Let $\mathbf{U}\in\mathbb{R}^{N\times d}$ denote the final sample embedding obtained from each method, where $d$ is the embedding dimension. For GDTD-MVC, $\mathbf{U}=\mathbf{H}^{\top}$. Each embedding coordinate is normalized across samples as $\widetilde{U}_{nr}=U_{nr}/\max(\|\mathbf{U}_{:r}\|_2,\epsilon)$, where $\epsilon$ is machine precision. This normalization prevents differences in coordinate magnitudes from disproportionately influencing the subsequent distance-based clustering procedure. We then apply $k$-means with $K=2$, using 20 restarts and a maximum of 300 iterations. The restart with the smallest within-cluster sum of squares supplies the partition for all clustering metrics. Within each method and depth, the configuration with the highest mean embedding silhouette coefficient (Sil) across the five initializations is selected, with lower mean reconstruction error (RecErr) breaking ties. Generated labels are used only for model evaluation. Clustering performance is evaluated using four metrics: clustering accuracy (ACC), arithmetic-normalized mutual information (NMI), adjusted Rand index (ARI), and RecErr. Results are reported as the mean $\pm$ sample standard deviation over five random initializations on the same generated data. 

\subsection{Clustering and reconstruction results}\label{sec:sim-results}

Table~\ref{tab:sim-performance} summarizes the clustering and reconstruction performance of GDTD-MVC and MVC-DMF-PA under the two simulation scenarios. GDTD-MVC achieves substantially higher agreement with the generating groups across all evaluated depths in both scenarios. In particular, it maintains high clustering performance when the structured nuisance in view 3 is amplified, whereas the performance of MVC-DMF-PA deteriorates. In contrast, MVC-DMF-PA achieves lower reconstruction errors. Since reconstruction captures both group-related and group-unrelated variation in the observations, better reconstruction does not necessarily correspond to better recovery of the underlying groups. The individual contributions of the components of GDTD-MVC are further examined in Section~\ref{sec:sim-ablation}.

An examination of the factorization depth reveals an interesting pattern. For GDTD-MVC, the single-layer ($M=1$) and multi-layer ($M=2, 3$) configurations yield identical ACC, NMI, and ARI, and only RecErr changes slightly. The selected settings coincide across depths ($R=2$ and $\beta=100$, the largest value in the grid, with $\gamma=50$ in Scenario~1 and $\gamma=2$ in Scenario~2). For every initialization replicate, the cluster assignments are identical across depths, and the embeddings $\mathbf{H}$ at $M=2,3$ differ from those at $M=1$ by a relative Frobenius difference below $4\times10^{-4}$. At smaller values of the graph regularization parameter, the depth does change the assignments: with $R=2$ and the same $\gamma$, up to $64$ samples were reassigned at $\beta=1$ and up to $145$ samples at $\beta=0.01$. These results suggest that the effect of factorization depth depends on the strength of graph regularization, although they do not establish a clustering advantage from increasing depth.



\begin{table*}[t]
\centering
\caption{Clustering and reconstruction performance on the simulated data.}
\label{tab:sim-performance}
\begingroup\scriptsize\setlength{\tabcolsep}{3pt}\renewcommand{\arraystretch}{1.1}
\resizebox{\textwidth}{!}{\begin{tabular}{lcccc@{\hspace{0.4cm}}cccc}
\toprule
&\multicolumn{4}{c}{\textbf{Scenario 1}}&\multicolumn{4}{c}{\textbf{Scenario 2}}\\
\cmidrule(lr){2-5}\cmidrule(lr){6-9}
Method & ACC $\uparrow$ & NMI $\uparrow$ & ARI $\uparrow$ & RecErr $\downarrow$ & ACC $\uparrow$ & NMI $\uparrow$ & ARI $\uparrow$ & RecErr $\downarrow$\\
\midrule
MVC-DMF-PA ($M=1$) & \shortstack{$0.7540$\\$\pm 0.0935$} & \shortstack{$0.2920$\\$\pm 0.1502$} & \shortstack{$0.2844$\\$\pm 0.1514$} & \shortstack{$0.2308$\\$\pm 0.0540$} & \shortstack{$0.6160$\\$\pm 0.0632$} & \shortstack{$0.1017$\\$\pm 0.0592$} & \shortstack{$0.0653$\\$\pm 0.0418$} & \shortstack{$0.1106$\\$\pm 0.0078$}\\[2pt]
MVC-DMF-PA ($M=2$) & \shortstack{$0.7195$\\$\pm 0.0788$} & \shortstack{$0.2781$\\$\pm 0.0776$} & \shortstack{$0.2113$\\$\pm 0.1289$} & \shortstack{$0.1337$\\$\pm 0.0135$} & \shortstack{$0.6715$\\$\pm 0.0639$} & \shortstack{$0.1330$\\$\pm 0.0485$} & \shortstack{$0.1290$\\$\pm 0.0903$} & \shortstack{$0.2176$\\$\pm 0.0662$}\\[2pt]
MVC-DMF-PA ($M=3$) & \shortstack{$0.7250$\\$\pm 0.0924$} & \shortstack{$0.2884$\\$\pm 0.1059$} & \shortstack{$0.2285$\\$\pm 0.1519$} & \shortstack{$0.1775$\\$\pm 0.0682$} & \shortstack{$0.6505$\\$\pm 0.0481$} & \shortstack{$0.1701$\\$\pm 0.0679$} & \shortstack{$0.0967$\\$\pm 0.0567$} & \shortstack{$0.1920$\\$\pm 0.0603$}\\[2pt]
GDTD-MVC ($M=1$) & \shortstack{$0.9965$\\$\pm 0.0049$} & \shortstack{$0.9746$\\$\pm 0.0352$} & \shortstack{$0.9861$\\$\pm 0.0194$} & \shortstack{$0.3622$\\$\pm 0.0074$} & \shortstack{$0.9890$\\$\pm 0.0128$} & \shortstack{$0.9332$\\$\pm 0.0713$} & \shortstack{$0.9569$\\$\pm 0.0501$} & \shortstack{$0.3753$\\$\pm 0.0061$}\\[2pt]
GDTD-MVC ($M=2$) & \shortstack{$0.9965$\\$\pm 0.0049$} & \shortstack{$0.9746$\\$\pm 0.0352$} & \shortstack{$0.9861$\\$\pm 0.0194$} & \shortstack{$0.3631$\\$\pm 0.0074$} & \shortstack{$0.9890$\\$\pm 0.0128$} & \shortstack{$0.9332$\\$\pm 0.0713$} & \shortstack{$0.9569$\\$\pm 0.0501$} & \shortstack{$0.3757$\\$\pm 0.0061$}\\[2pt]
GDTD-MVC ($M=3$) & \shortstack{$0.9965$\\$\pm 0.0049$} & \shortstack{$0.9746$\\$\pm 0.0352$} & \shortstack{$0.9861$\\$\pm 0.0194$} & \shortstack{$0.3641$\\$\pm 0.0067$} & \shortstack{$0.9890$\\$\pm 0.0128$} & \shortstack{$0.9332$\\$\pm 0.0713$} & \shortstack{$0.9569$\\$\pm 0.0501$} & \shortstack{$0.3762$\\$\pm 0.0058$}\\[2pt]
\bottomrule\end{tabular}}\endgroup
\par\smallskip\begin{minipage}{\textwidth}\footnotesize Note: Each cell gives the mean above the sample SD. All clustering metrics use the same fitted partition. Settings are selected by mean Sil within each method and depth. The GDTD-MVC partitions are identical across depths for every initialization replicate.\end{minipage}
\end{table*}

\begin{figure}[!htbp]
\centering
\includegraphics[width=\linewidth]{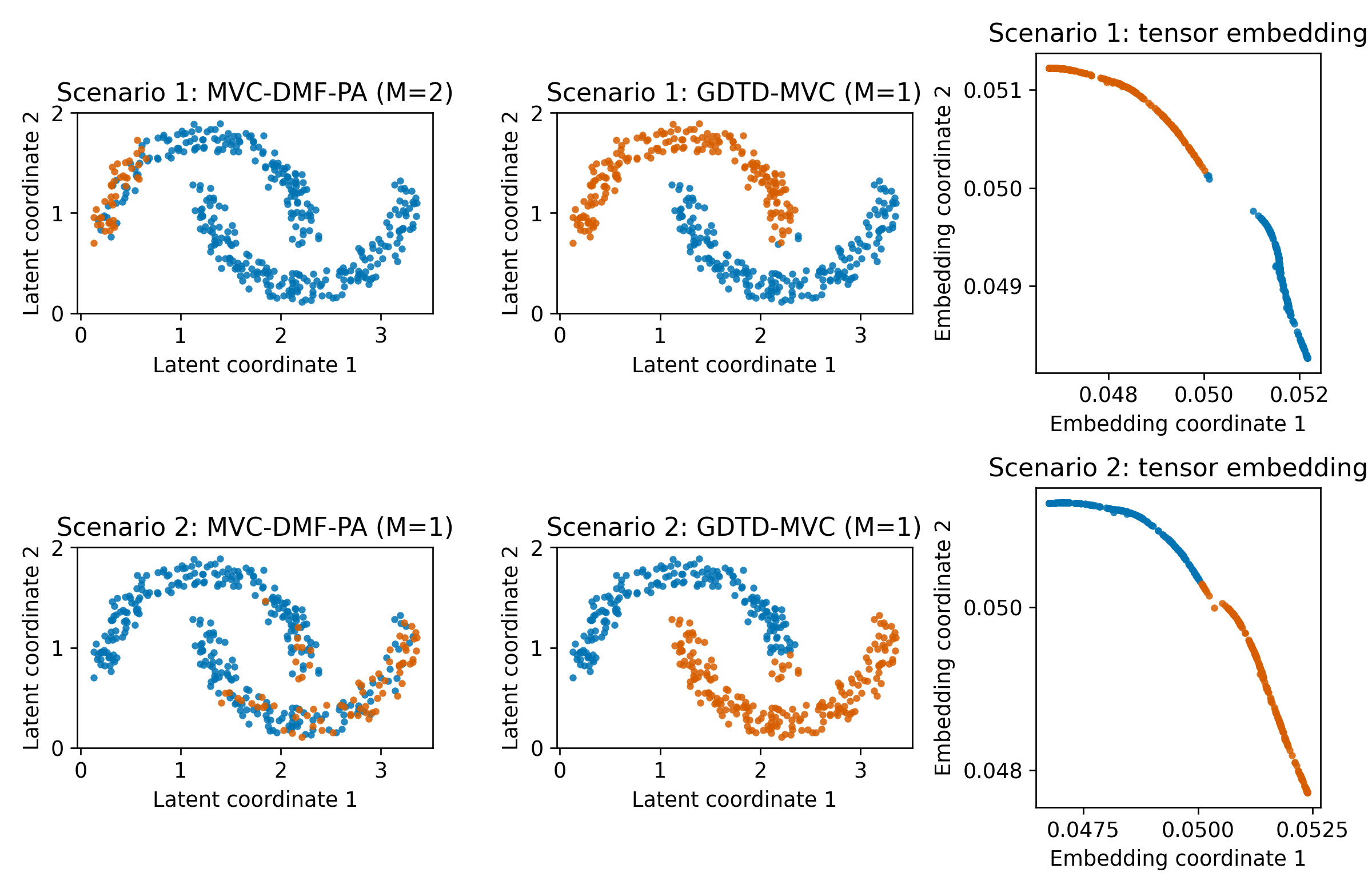}
\caption{Clustering assignments and learned embeddings for Scenarios~1 and~2.}  
\label{fig:sim-clustering}
\end{figure}

Figure~\ref{fig:sim-clustering} visualizes the clustering results and learned representations under the two simulation scenarios. The left and middle columns show the samples in their generating coordinates $s_n$, with colors indicating the cluster assignments obtained by MVC-DMF-PA and GDTD-MVC, respectively. These plots illustrate how well each method recovers the underlying two-moons structure. The right column presents the same samples in the two-dimensional normalized embedding space learned by GDTD-MVC, using the corresponding cluster assignments for coloring. This visualization provides additional insight into how GDTD-MVC organizes the samples in its learned representation space. 

\subsection{Ablation study}\label{sec:sim-ablation}

We examine the effects of the sample-factor decomposition, graph regularization, adaptive view weighting, and tensor feature structure by modifying one component at a time of the selected GDTD-MVC model while holding the remaining hyperparameters fixed. The No-layers variant removes the sample-factor decomposition and shares the sample factor directly across views, $(\mathbf{A}^{(v)})^{\top}=\mathbf{H}$ with $\mathbf{H}\in\mathbb R_+^{R\times N}$. The No-graph variant sets $\beta=0$, and the Uniform-weights variant fixes all view weights at $1/3$. The Flattened-features variant removes the tensor structure of the feature patterns. In GDTD-MVC, each feature pattern of view $v$ is the outer product of $b_r^{(v)}\in\mathbb R_+^{I_v}$ and $c_r^{(v)}\in\mathbb R_+^{J_v}$, a rank-one $I_v\times J_v$ array. The Flattened-features variant replaces it with an unconstrained nonnegative vector of length $I_vJ_v$; that is, it applies the same model to $\mathbf{X}_{\mathrm{flat}}^{(v)}$ with a basis matrix in place of $\mathbf{B}^{(v)}$ and $\mathbf{C}^{(v)}$. Because the graph construction, the adaptive weighting scheme, the sample-factor decomposition, and the preprocessing are retained, this variant isolates the effect of the tensor structure. 

\begin{table*}[t]\centering
\caption{Ablation study of sample-factor decomposition, graph regularization, adaptive view weighting, and tensor feature structure at fixed GDTD-MVC settings. Results are reported as mean and sample standard deviation over five matched initializations.}
\label{tab:sim-ablation}
\begingroup\scriptsize\setlength{\tabcolsep}{4pt}\renewcommand{\arraystretch}{1.15}
\resizebox{\textwidth}{!}{\begin{tabular}{lcccccccc}
\toprule
&\multicolumn{4}{c}{\textbf{Scenario 1}}&\multicolumn{4}{c}{\textbf{Scenario 2}}\\
\cmidrule(lr){2-5}\cmidrule(lr){6-9}
Variant & ACC & NMI & ARI & RecErr & ACC & NMI & ARI & RecErr\\\midrule
Full & $0.9965\pm 0.0049$ & $0.9746\pm 0.0352$ & $0.9861\pm 0.0194$ & $0.3622\pm 0.0074$ & $0.9890\pm 0.0128$ & $0.9332\pm 0.0713$ & $0.9569\pm 0.0501$ & $0.3753\pm 0.0061$\\[3pt]
No-layers & $0.9965\pm 0.0049$ & $0.9746\pm 0.0352$ & $0.9861\pm 0.0194$ & $0.3660\pm 0.0037$ & $0.9925\pm 0.0106$ & $0.9524\pm 0.0613$ & $0.9705\pm 0.0415$ & $0.3785\pm 0.0020$\\[3pt]
No-graph & $0.8415\pm 0.0014$ & $0.3695\pm 0.0032$ & $0.4652\pm 0.0037$ & $0.0625\pm 0.0001$ & $0.8425\pm 0.0018$ & $0.3719\pm 0.0043$ & $0.4679\pm 0.0049$ & $0.1637\pm 0.0002$\\[3pt]
Uniform-weights & $0.9965\pm 0.0049$ & $0.9746\pm 0.0352$ & $0.9861\pm 0.0194$ & $0.3623\pm 0.0072$ & $0.7280\pm 0.0054$ & $0.3090\pm 0.0098$ & $0.2066\pm 0.0098$ & $0.3812\pm 0.0000$\\[3pt]
Flattened-features & $0.9965\pm 0.0049$ & $0.9746\pm 0.0352$ & $0.9861\pm 0.0194$ & $0.3630\pm 0.0074$ & $0.9890\pm 0.0128$ & $0.9332\pm 0.0713$ & $0.9569\pm 0.0501$ & $0.3714\pm 0.0066$\\[3pt]
\bottomrule\end{tabular}}\endgroup
\par\smallskip
\end{table*}

Table~\ref{tab:sim-ablation} summarizes the ablation results and illustrates the distinct roles of the components of GDTD-MVC. Removing the sample-factor decomposition (No-layers) has little effect on clustering performance under the selected settings, although the full model achieves slightly lower reconstruction errors in both scenarios. This observation is consistent with the additional reconstruction flexibility introduced by the view-specific transformations. However, this flexibility does not translate into improved cluster recovery in the considered scenarios. One possible explanation is that the generating sample coefficients across views are only slightly perturbed versions of the same latent coordinates, making a directly shared sample factor potentially sufficient for recovering the underlying group structure. In contrast, graph regularization plays a substantial role in recovering the underlying groups. Removing the graph term considerably reduces clustering performance in both scenarios despite improving reconstruction. The contribution of adaptive view weighting is particularly evident in Scenario~2, where uniform weighting substantially degrades clustering performance in the presence of amplified nuisance variation. Its effect is negligible in Scenario~1, where the selected view weights are already nearly uniform.

The learned view weights provide further insight into the role of adaptive weighting. The selected models assign nearly uniform weights to the three views in Scenario~1, whereas substantially less weight is assigned to view 3 in Scenario~2, where the structured nuisance is amplified. However, because the selected values of $\gamma$ differ between the two scenarios, this comparison alone does not isolate the effect of nuisance variation. To further examine the role of $\gamma$, we compare $\gamma=2$ and $\gamma=50$ while holding the remaining settings and initialization replicates fixed. In Scenario~1, clustering performance is largely insensitive to this change. In Scenario~2, however, increasing $\gamma$ makes the view weights more uniform and substantially reduces clustering performance. These results suggest that allowing sufficiently differentiated view weights can be beneficial when the views contain unequal amounts of group-unrelated variation.


\section{Case study} \label{sec:CaseStudy}
This section applies GDTD-MVC to a multi-omics dataset from the Inflammatory Bowel Disease Multi'omics Database (IBDMDB; \url{https://ibdmdb.org}), generated in the second phase of the Integrative Human Microbiome Project \citep{lloyd2019multi}. The study followed participants with Crohn's disease (CD), ulcerative colitis (UC), and no inflammatory bowel disease (non-IBD) for about one year and collected stool samples and intestinal biopsies. We integrate a tensor-valued view of host gene expression in intestinal biopsies with two matrix-valued views of stool, and examine whether the resulting clusters reflect the diagnostic groups.

\subsection{Data description and preprocessing}\label{sec:case-data}

We use three complementary views of the multi-omics data from the same participants: host transcriptomics of rectal and ileal biopsies (HTX), species relative abundances from stool metagenomes (MGX), and untargeted stool metabolomics (MBX). Since the objective is to identify participant-level subgroups, each participant is represented by one profile per view. The stool profiles of IBD patients change between active and quiescent periods \citep{lloyd2019multi}, and a profile averaged over all visits of a patient can mix both states. Therefore, we represent each CD and UC patient using stool samples associated with elevated fecal calprotectin levels. Each stool sample was assigned the participant's calprotectin measurement nearest in time within two weeks before or after the sample. CD and UC samples were retained if this value was at least $100\,\mu$g/g, a commonly used cutoff for separating active from inactive disease \citep{lin2014meta}; in UC, values below $100\,\mu$g/g predict histologic remission \citep{singh2025predictive}. Samples without a calprotectin value were excluded. All non-IBD stool samples and all biopsies were exempt from this calprotectin-based selection. Because this criterion applies only to CD and UC patients, the diagnosis affects which stool samples enter the data. The diagnoses are not directly used in model fitting or in the primary silhouette-based hyperparameter selection. However, the cohort definition and the MBX transformation described below were chosen through exploratory comparisons of several alternatives on the same participants, as discussed at the end of Section~\ref{sec:case-interpretation}.

We included participants with at least one retained MGX sample, at least one retained MBX sample, and at least one biopsy from each of the rectum and the ileum. This yields $N=55$ participants (20 CD, 15 UC, and 20 non-IBD). Each view of a participant is the average over the participant's retained samples (581 MGX samples, 207 MBX samples, and 122 biopsies in total). For 50 of the 55 participants, at least one retained stool sample was collected within two weeks of a biopsy; the averaged profiles of a participant therefore do not necessarily refer to the same time point. Table~\ref{tab:case-views} summarizes the data views. HTX is the tensor-valued view. For each remaining biopsy, read counts are converted to counts per million (CPM) and transformed by $\log_2(1+\mathrm{CPM})$, and the profiles are averaged per participant and location. Because host transcriptional profiles vary substantially across biopsy locations \citep{lloyd2019multi}, we keep the rectal and ileal profiles of each participant separate rather than averaging them; the two locations form the second mode of the tensor. We retain the 500 genes with the largest variance across all participant--location profiles.

\begin{table}[!htbp]
\centering
\caption{Multi-omics views of the IBDMDB case-study cohort ($N=55$).}
\label{tab:case-views}
\begingroup\footnotesize\setlength{\tabcolsep}{4pt}
\begin{tabular}{@{}llll@{}}
\toprule
View & Specimen & Modes & Size\\
\midrule
HTX & Rectal and ileal biopsies & gene $\times$ location $\times$ participant & $500\times2\times55$\\
MGX & Stool & species $\times$ participant & $201\times55$\\
MBX & Stool & metabolite $\times$ participant & $512\times55$\\
\bottomrule
\end{tabular}\endgroup
\end{table}

MGX contains species relative abundances, and species detected in at least 10\% of the participants are retained. MBX contains named metabolites; redundant ion features are removed, and metabolites are retained if their coefficient of variation across pooled quality-control samples is at most $0.2$ and they are detected in at least 80\% of the participants. A non-detected value is replaced by half of the metabolite's smallest observed value, and each sample is transformed by $\log(1+x/c)$ with $c=10^6$, which compresses the wide intensity range while keeping low intensities on an approximately linear scale. MGX and MBX have no natural second feature mode and enter as matrices, for which the CP model in Eq.~\eqref{eq:cp} reduces to $\mathbf{X}^{(v)}\approx \mathbf{B}^{(v)}\mathbf{A}^{(v)\top}$.

\subsection{Comparison and evaluation protocol}\label{sec:case-protocol}

This subsection describes only the settings specific to the case study; model fitting, selection, and evaluation follow the protocol described in Section~\ref{sec:sim-protocol}. The number of clusters is set to $K=3$, matching the three diagnostic groups, and the graph uses $k=7$ nearest neighbors. For GDTD-MVC, we consider all combinations of $R\in\{3,6\}$, $M\in\{1,2,3\}$, both width rules in Eq.~\eqref{eq:sim-widths}, $\beta\in\{0,10^{-5},10^{-4},10^{-3},10^{-2},10^{-1},1,10,100\}$, and $\gamma\in\{1.25,1.5,2,3,\ldots,10\}$, resulting in 792 distinct configurations after excluding duplicate layer-width sequences. MVC-DMF-PA uses the width rules and $\lambda$ values of Section~\ref{sec:sim-protocol} with $K=3$, that is, $\boldsymbol{p}\in\{[3],[6,3],[9,6,3],[12,6,3]\}$, and receives the HTX view flattened into a $1000\times55$ matrix together with MGX and MBX. Both methods receive the same Frobenius-scaled views, to which MVC-DMF-PA additionally applies the samplewise $\ell_2$ normalization of its implementation, as in Section~\ref{sec:sim-protocol}. Each configuration is fitted from five random initializations.

In addition to the primary silhouette-based model selection, we conduct a label-informed reference analysis to examine the diagnostic agreement attainable within the evaluated hyperparameter grid. For each method and depth, we select the configuration with the highest mean NMI across the five initialization replicates, breaking ties by the lowest mean RecErr. Because the diagnoses are used for both configuration selection and evaluation, these results serve only as retrospective references. To examine the sensitivity of the GDTD-MVC results to the iteration limit, we also fit the configurations without the limit of 300 iterations, retaining the stopping tolerance of $10^{-6}$, and repeat model selection using Sil and NMI. We also apply $k$-means with 20 restarts directly to the samplewise $\ell_2$-normalized features of each view and of all views concatenated, repeated with five random seeds. For the $k$-means reference analyses, variability across seeds reflects only the $k$-means initialization, whereas for the factorization methods it reflects the factorization initialization.

\subsection{Clustering results and analysis}\label{sec:case-results}

\begin{table*}[t]
\centering
\caption{Clustering and reconstruction on the IBDMDB cohort ($N=55$, $K=3$) under silhouette-based model selection.}
\label{tab:case-performance}
\begingroup\footnotesize\setlength{\tabcolsep}{5pt}\renewcommand{\arraystretch}{1.15}
\begin{tabular}{lcccc}
\toprule
Method & ACC $\uparrow$ & NMI $\uparrow$ & ARI $\uparrow$ & RecErr $\downarrow$\\
\midrule
MVC-DMF-PA ($M=1$) & $0.4109\pm0.0163$ & $0.0487\pm0.0038$ & $-0.0088\pm0.0032$ & $0.3712\pm0.0032$\\
MVC-DMF-PA ($M=2$) & $0.3927\pm0.0163$ & $0.0438\pm0.0140$ & $-0.0127\pm0.0040$ & $0.3716\pm0.0080$\\
MVC-DMF-PA ($M=3$) & $0.4073\pm0.0163$ & $0.0490\pm0.0042$ & $-0.0093\pm0.0031$ & $0.3735\pm0.0052$\\
GDTD-MVC ($M=1$) & $0.5455\pm0.0000$ & $0.2693\pm0.0000$ & $0.2158\pm0.0000$ & $0.4888\pm0.0000$\\
GDTD-MVC ($M=2$) & $0.5455\pm0.0000$ & $0.2693\pm0.0000$ & $0.2158\pm0.0000$ & $0.4888\pm0.0000$\\
GDTD-MVC ($M=3$) & $0.5455\pm0.0000$ & $0.2693\pm0.0000$ & $0.2158\pm0.0000$ & $0.4888\pm0.0000$\\
\bottomrule
\end{tabular}\endgroup
\par\smallskip\begin{minipage}{\textwidth}\footnotesize Note: Settings are selected by mean Sil within each method and depth: MVC-DMF-PA, $\lambda=1$ with $\boldsymbol p=[3]$, $[6,3]$, and $[9,6,3]$; GDTD-MVC, $\beta=100$ and $\gamma=5$ with $(R,\boldsymbol p)=(6,[6])$, $(6,[12,6])$, and $(3,[12,6,3])$ for $M=1,2,3$. The majority-class proportion is $0.3636$.\end{minipage}
\end{table*}

Table~\ref{tab:case-performance} summarizes the clustering and reconstruction performance on the IBDMDB case. GDTD-MVC achieves higher diagnostic agreement than MVC-DMF-PA across all evaluated depths, whereas MVC-DMF-PA achieves lower reconstruction errors. As in the simulation study, better reconstruction does not necessarily correspond to better recovery of the groups of interest. All selected GDTD-MVC fits satisfy the stopping criterion before the iteration limit, whereas all selected MVC-DMF-PA fits reach the iteration limit. 


The effect of factorization depth depends on the hyperparameter settings. Under silhouette-based model selection, the single-layer and multi-layer GDTD-MVC models yield identical partitions across all initialization replicates. This behavior extends beyond the selected configurations: within the configurations with $\gamma\in\{2,3,\ldots,10\}$ and $\beta\geq0.1$, $96$--$97\%$ of the pairwise comparisons among $M=1,2,3$ yield identical partitions under matched settings and initializations. At smaller values of $\beta$, the fitted partitions differ across depths, and substantial variability also occurs across initializations; the corresponding fits often reach the iteration limit. Thus, factorization depth can affect the learned partitions, although increasing the depth does not consistently improve diagnostic agreement. The label-informed analysis below further examines the differences across depths and their sensitivity to the iteration limit. The silhouette-selected GDTD-MVC models assign the same nonuniform view weights across all evaluated depths, with $\alpha=(0.395,0.238,0.367)$ for HTX, MGX, and MBX, respectively. With the remaining selected settings fixed, increasing $\gamma$ from $3$ to $10$ makes the learned view weights more uniform without altering the fitted partition.


Furthermore, the remaining participant-level variation is concentrated predominantly along a single direction. For the silhouette-selected models with $M=1,2,3$, the effective rank of $\mathbf{H}_c$, defined as the exponential of the entropy of its normalized squared singular values, ranges from $1.00$ to $1.12$, with the leading singular component accounting for at least $97.6\%$ of its squared Frobenius norm. Consequently, the consistency of the fitted partitions across depths and initializations occurs in a regime where clustering relies on very small differences among participants in the learned embeddings. The mechanism underlying this behavior warrants further investigation.

\begin{table*}[t]
\centering
\caption{Label-informed reference on the IBDMDB cohort ($N=55$, $K=3$) under NMI-based model selection with a maximum of 300 iterations.}
\label{tab:case-best-nmi}
\begingroup\footnotesize\setlength{\tabcolsep}{4pt}\renewcommand{\arraystretch}{1.15}
\begin{tabular}{lccccc}
\toprule
Method & ACC $\uparrow$ & NMI $\uparrow$ & ARI $\uparrow$ & RecErr $\downarrow$ \\ 
\midrule
MVC-DMF-PA ($M=1$) & $0.4400\pm0.0566$ & $0.1008\pm0.0432$ & $0.0238\pm0.0453$ & $0.3543\pm0.0006$ \\ 
MVC-DMF-PA ($M=2$) & $0.4327\pm0.0299$ & $0.1014\pm0.0498$ & $0.0303\pm0.0373$ & $0.3554\pm0.0021$ \\ 
MVC-DMF-PA ($M=3$) & $0.4473\pm0.0276$ & $0.1264\pm0.0642$ & $0.0633\pm0.0582$ & $0.3555\pm0.0020$ \\ 
GDTD-MVC ($M=1$) & $0.6764\pm0.0394$ & $0.3472\pm0.0461$ & $0.2822\pm0.0494$ & $0.4291\pm0.0022$ \\ 
GDTD-MVC ($M=2$) & $0.5636\pm0.0000$ & $0.2835\pm0.0000$ & $0.2096\pm0.0000$ & $0.4879\pm0.0000$ \\ 
GDTD-MVC ($M=3$) & $0.5636\pm0.0000$ & $0.2835\pm0.0000$ & $0.2096\pm0.0000$ & $0.4879\pm0.0001$ \\ 
\bottomrule
\end{tabular}\endgroup
\par\smallskip
\begin{minipage}{\textwidth}\footnotesize
Note: Settings are selected by mean NMI within each method and depth, with lower mean RecErr breaking ties. The selected MVC-DMF-PA settings are $\lambda=0.005$, $0.001$, and $0.001$ with $\boldsymbol{p}=[3]$, $[6,3]$, and $[9,6,3]$, respectively. The selected GDTD-MVC settings are $(R,\beta,\gamma,\boldsymbol{p})=(6,10^{-4},1.5,[6])$, $(3,0.1,1.5,[6,3])$, and $(3,0.1,1.5,[12,6,3])$ for $M=1,2,3$, respectively. Results are reported as means $\pm$ sample SD over five initializations, except for Sil, for which only the means are reported. Sil is computed in each method's normalized embedding. Because the diagnoses are used for both configuration selection and evaluation, these results may be optimistic.
\end{minipage}
\end{table*}

For both GDTD-MVC and MVC-DMF-PA, the configurations selected by Sil do not necessarily achieve the highest agreement with the diagnoses. Table~\ref{tab:case-best-nmi} reports the label-informed reference obtained by selecting the configuration with the highest mean NMI. Under this criterion, GDTD-MVC achieves higher diagnostic agreement than MVC-DMF-PA across all evaluated depths. Unlike the silhouette-selected results, the label-informed results exhibit differences across depths, with the single-layer GDTD-MVC model achieving higher ACC, NMI, and ARI than the multi-layer models. The selected single-layer model also slightly exceeds $k$-means on HTX alone in all three external clustering metrics. However, these improvements come from label-informed selection and do not establish an advantage to multi-view integration under unsupervised model selection. Moreover, the selected single-layer configuration uses weak graph regularization, and none of its five fits satisfies the stopping criterion within the iteration limit.



The discrepancy between silhouette-based and label-informed selection is evident for both methods. For MVC-DMF-PA, the silhouette-selected configurations attain high mean silhouette values of $0.81$--$0.82$ despite their low diagnostic agreement, whereas the NMI-selected configurations attain lower mean silhouette values of $0.43$--$0.47$. Nearly all of the silhouette-selected MVC-DMF-PA partitions contain a cluster of only one or two participants. Across the grid, higher silhouette values also tend to accompany lower NMI and smaller minimum cluster sizes. A similar discrepancy is observed for GDTD-MVC. The NMI-selected single-layer model in Table~\ref{tab:case-best-nmi} achieves higher diagnostic agreement than the silhouette-selected model despite its substantially lower mean silhouette value. This discrepancy persists when the iteration limit is removed: the silhouette-selected GDTD-MVC models attain a mean NMI of $0.2693$ at all three depths, whereas the NMI-selected configurations attain higher values. Thus, the discrepancy between the two selection criteria cannot be attributed solely to the iteration limit.

These observations highlight the distinction between cluster separation in the learned embedding and agreement with externally defined diagnostic groups. Since silhouette is a label-free criterion and is not designed to recover the diagnoses, this discrepancy does not necessarily indicate a limitation of the criterion itself. Furthermore, the label-informed results do not establish that the selected configurations would generalize to an independent cohort.

\subsection{Clinical and biological interpretation}\label{sec:case-interpretation}

\begin{table}[t]
\centering
\caption{Cross-tabulation of the silhouette-selected GDTD-MVC partition ($M=1,2,3$, identical in every initialization) and the diagnoses.}
\label{tab:case-contingency}
\begingroup\footnotesize\setlength{\tabcolsep}{6pt}
\begin{tabular}{lcccc}
\toprule
Cluster & CD & UC & non-IBD & Total\\
\midrule
1 & 7 & 12 & 0 & 19\\
2 & 11 & 2 & 16 & 29\\
3 & 2 & 1 & 4 & 7\\
\midrule
Total & 20 & 15 & 20 & 55\\
\bottomrule
\end{tabular}\endgroup
\end{table}

\begin{figure}[!htbp]
\centering
\includegraphics[width=\linewidth]{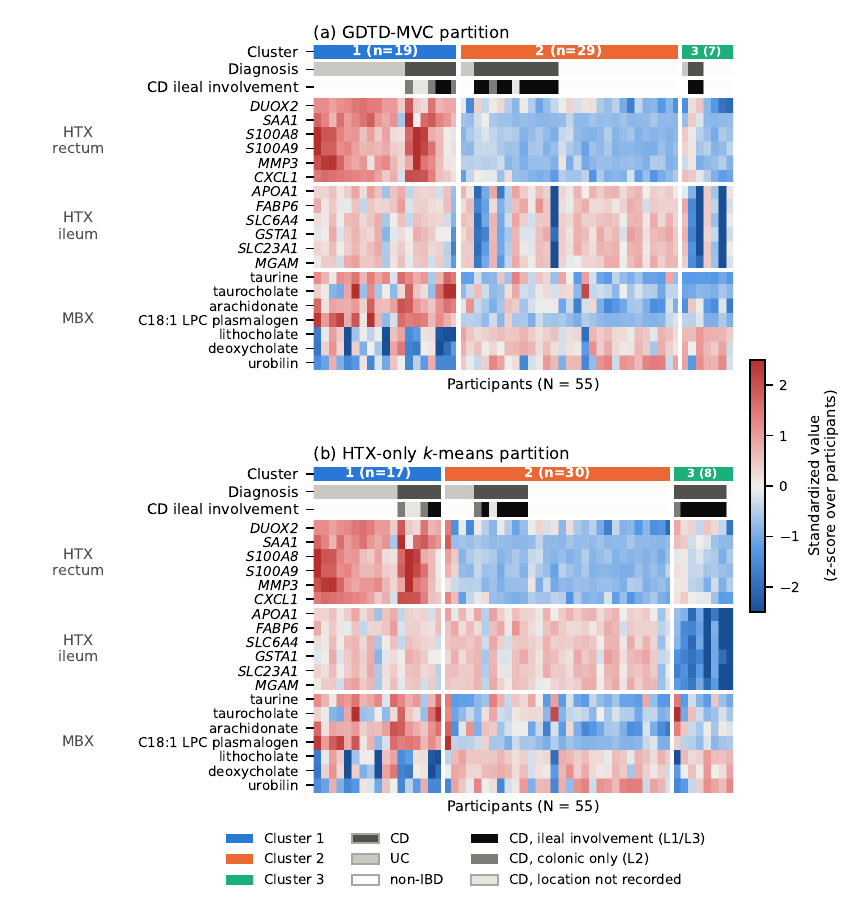}
\caption{Representative HTX genes and MBX metabolites of the 55 participants, ordered by (a) the silhouette-selected GDTD-MVC partition and (b) the HTX-only $k$-means partition. Cluster numbers are defined within each partition, so the same number does not denote the same group of participants in the two panels. Within each cluster, participants are ordered by diagnosis and by the mean standardized value of the six rectal genes. Each row is standardized across the 55 participants (values truncated at $\pm2.5$), and both panels use the same participants, rows, standardization, and color scale. The features were chosen from the post hoc comparisons in Section~\ref{sec:case-interpretation} to illustrate the characterization of the clusters and do not constitute an independent validation; MGX is not shown because no species differed at $q<0.05$ between Cluster~1 and the other participants.}
\label{fig:case-heatmap}
\end{figure}

Table~\ref{tab:case-contingency} summarizes the silhouette-selected GDTD-MVC partition and the diagnoses. Cluster~1 consists exclusively of IBD patients and includes most of the UC patients, whereas Clusters~2 and~3 contain all non-IBD participants and most CD patients. To characterize the clusters, we compare features between groups of participants using standardized mean differences ($d$) and Mann--Whitney tests with Benjamini--Hochberg correction within each view and biopsy location. Since the clusters are derived from the same molecular features being compared, these post hoc analyses are intended to characterize the resulting partitions rather than to provide independent statistical validation. We therefore focus on effect sizes and molecular patterns, with representative features shown in Figure~\ref{fig:case-heatmap}.

Members of Cluster~1 show higher rectal expression of genes such as \textit{DUOX2}, \textit{SAA1}, \textit{S100A8}, \textit{S100A9}, \textit{MMP3}, and \textit{CXCL1} ($d=2.8$--$3.9$), whereas the differences in the ileal profiles are small (all $|d|<0.8$, and no ileal gene with $q<0.05$). We refer to this pattern as the rectal expression signature of Cluster~1. In ileal biopsies of pediatric patients, a \textit{DUOX2} co-expression signature has been reported to be induced in UC and in both colon-only and ileal CD \citep{haberman2014pediatric}; here, the higher \textit{DUOX2} expression of Cluster~1 is observed in the rectum.

The rectal pattern is consistent with the recorded disease location. UC involves the rectum \citep{ungaro2017ulcerative}; the five CD patients in Cluster~1 whose Montreal location \citep{satsangi2006montreal} is recorded have colonic or ileocolonic involvement, and none of the six CD patients with ileal disease without colonic involvement is in Cluster~1. For each CD patient, we took, for every week with a retained stool sample, the Harvey--Bradshaw index (HBI) recorded nearest to that week within two weeks, and summarized these values by their median. The median of these participant-level values was $3$ in Cluster~1 and $1$ in the other clusters ($n=7$ and $13$, respectively). No clear difference in calprotectin was observed: the median of the participant-level median calprotectin of the retained samples is $234$ and $215\,\mu$g/g for IBD patients in Cluster~1 and in the other clusters, respectively, although every retained IBD sample has a calprotectin of at least $100\,\mu$g/g by construction.

Cluster~1 also differs from the other participants in MBX ($191$ of $512$ metabolites with $q<0.05$), whereas MGX shows no species with $q<0.05$. Because Cluster~1 consists exclusively of participants with IBD, these differences may partially reflect differences between participants with IBD and non-IBD. To examine whether these differences are also present within the IBD population, we compare Cluster~1 with the other IBD patients only. In this comparison, $106$ of the $512$ metabolites have $q<0.05$, and the mean differences standardized in metabolites are similar to those of the comparison with all other participants (Spearman correlation $0.95$). Cluster~1 shows higher levels of lysophospholipids, such as C18:1 LPC plasmalogen ($d=2.37$), of arachidonate ($d=2.10$), and of taurine ($d=1.87$), and lower levels of secondary bile acids, such as lithocholate ($d=-1.38$) and deoxycholate ($d=-1.15$), and of urobilin ($d=-1.19$); these effect sizes refer to the metabolite features shown in Figure~\ref{fig:case-heatmap}. These patterns are broadly consistent with previously reported trends in the stool metabolome of individuals with IBD, including lower levels of secondary bile acids and tetrapyrroles and higher levels of polyunsaturated fatty acids \citep{franzosa2019gut,lloyd2019multi}; the latter study is based on the same IBDMDB data, so the agreement with it is not an external validation. However, differences in diagnostic composition and treatment may also contribute to the observed metabolite patterns.

Although $k$-means on HTX alone achieves higher diagnostic agreement than the silhouette-selected GDTD-MVC models (Table~\ref{tab:case-performance}), the two partitions share a group characterized by the rectal expression signature. The 17 participants of HTX-only Cluster~1 all belong to Cluster~1 of GDTD-MVC, and the rectal expression differences of the two groups from the other participants are nearly identical (correlation $0.99$ over the 500 genes). The partitions differ in the grouping of the remaining participants. HTX-only $k$-means forms a cluster of seven CD patients and one non-IBD participant with lower ileal expression of genes such as \textit{APOA1} and \textit{FABP6} ($d=-4.1$ to $-4.9$ relative to the other participants; Figure~\ref{fig:case-heatmap}b). Six of these seven CD patients have ileal involvement, and an altered ileal \textit{APOA1} co-expression signature has been reported in pediatric CD \citep{haberman2014pediatric}. GDTD-MVC does not form this cluster, and these participants are distributed over its three clusters. Instead, Cluster~3 of GDTD-MVC is characterized by lower levels of taurine and taurine-conjugated bile acids relative to Cluster~2, with no HTX gene showing a difference at $q<0.05$. Although these findings characterize differences between the two partitions, they do not establish an advantage of multi-view integration, since the two analyses differ in both their input views and clustering procedures.

The influence of factorization depth depends on the hyperparameter settings and the iteration budget. Although the silhouette-selected GDTD-MVC models yield identical partitions across depths and initializations, differences across depths are observed under other settings and under label-informed model selection. These differences also change when the iteration limit is removed, particularly for the multi-layer models. Nevertheless, increasing the factorization depth does not consistently improve diagnostic agreement. Moreover, the consistency of the silhouette-selected partitions occurs in a regime of substantial embedding degeneration. The discrepancy between silhouette-based and label-informed selection persists even when the fits are allowed to satisfy the stopping criterion. The case study therefore illustrates the applicability of GDTD-MVC to heterogeneous multi-omics data while highlighting challenges associated with factorization depth, embedding quality, and model selection.

\section{Discussion and conclusions} \label{sec:Conclusion}
The experiments clarify what the structured multi-view representation achieves and what remains unresolved. First, feature-mode factorization provides a parsimonious constraint for naturally multi-way assays. The simulation results demonstrate that preserving the tensor structure can substantially reduce the number of feature-mode factor parameters without compromising clustering performance. Second, the graph regularization improves ground-truth group recovery in the controlled simulations and diagnostic agreement in the case study despite a slight worse reconstruction fit. This shows a general design trade-off for healthcare representation learning: optimizing reconstruction alone need not recover clinically relevant patterns. However, strong graph regularization is also associated with substantial degeneration of the learned embeddings in the case study, indicating that partition stability alone does not establish the quality of the learned representation. The differences between silhouette-based and label-informed model selection further demonstrate that internal clustering indices and external diagnostic agreement capture different aspects of clustering performance. Evaluation should jointly examine stability, clinical relevance, biological interpretability, and sensitivity to preprocessing. Third, adaptive weighting was beneficial when a view was deliberately degraded in simulation, whereas its benefit for diagnostic agreement was not clearly established in the real-data example. The heterogeneous source scales and sparsities in the IBD study limit the interpretation of reconstruction-derived weights. 

In summary, this study develops a graph-regularized deep tensor factorization framework for heterogeneous multi-view observations. The proposed model preserves separable feature modes within tensor-valued views while learning a common sample representation. Controlled simulations demonstrate the parameter efficiency of tensor feature-mode factorization and support the conditional benefits of graph regularization and adaptive view weighting, particularly when one view is degraded. The real-world multi-omics study demonstrates the applicability of the framework to heterogeneous health data. Nevertheless, the experiments provide no consistent evidence that increasing factorization depth will always improve the clustering performance. These findings favor careful separation of reconstruction quality, latent space geometry, and external clinical validity. Future research should prioritize understanding the role of hierarchical factorization, mitigating embedding degeneration, biologically grounded cluster interpretation, and independent cohort validation.

\section*{Disclosure statement}
The authors declare no competing interests.

\section*{Funding}
No specific funding was received for this research.

\section*{Data availability statement}
The multi-omics data used are publicly available in the Inflammatory Bowel Disease Multi'omics Database (IBDMDB) at \url{https://ibdmdb.org/}. The codes for GDTD-MVC, including scripts for data preprocessing, simulation generation, and model evaluation, will be made publicly available upon publication of this article.

\appendix

\section{Theoretical analysis}

We analyze the descent property and the per-iteration computational complexity of Algorithm~\ref{alg:GDTD-MVC}. Let $\Theta$ denote the collection of all optimization variables, including the view-specific factors ($\mathbf{B}^{(v)}$ for every view, $\mathbf{C}^{(v)}$ for every tensor-valued view, and $\{\mathbf{Z}_m^{(v)}\}_{v=1,m=1}^{V,M}$), the shared representation $\mathbf{H}$, and the view weights $\alpha$, and let $F(\Theta)$ denote the objective in Eq.~\eqref{eq:objective}. For the theoretical analysis, we consider the sequence $\{\Theta^t\}_{t\ge0}$ generated from $\Theta^0$ by continuing the updates of Algorithm~\ref{alg:GDTD-MVC} without applying the numerical stopping criterion or the iteration limit, where $\Theta^{t+1}$ is obtained from $\Theta^t$ by one iteration of the outer loop.

\subsubsection{Descent and convergence of objective values}

We establish the monotonicity and convergence of the objective values generated by Algorithm~\ref{alg:GDTD-MVC}.

\begin{proposition}\label{prop:monotone}
    Suppose that the views and initial factors are nonnegative, the initial view weights lie in the simplex, $\beta\geq0$, and $\gamma>1$. Assume that the exact multiplicative updates are well-defined on the positive support of each factor and that $\hat R^{(v)}>0$ for all views throughout the iterations. Then, under the exact updates of Algorithm~\ref{alg:GDTD-MVC}, $F(\Theta^{t+1})\leq F(\Theta^t)$ for every $t\geq0$, and the sequence $\{F(\Theta^t)\}$ converges to a finite nonnegative limit.
\end{proposition}

\begin{proof}
    Since Algorithm~\ref{alg:GDTD-MVC} updates each block while fixing the remaining variables at their current values, it suffices to establish that each block update does not increase the objective function.

    \emph{(i) Updates of $\mathbf{B}^{(v)}$, $\mathbf{C}^{(v)}$, and $\mathbf{Z}_m^{(v)}$.}
    With the remaining factors fixed, the reconstruction subproblems for these factors take the general form $f(\mathbf{Y})=\|\mathbf{X}-\mathbf{U}\mathbf{Y}\mathbf{V}\|_F^2$, where $\mathbf{X}$, $\mathbf{U}$, and $\mathbf{V}$ are fixed nonnegative matrices. Let $\mathbf{P}=\mathbf{U}^\top\mathbf{U}$, $\mathbf{Q}=\mathbf{V}\mathbf{V}^\top$, and $\mathbf{E}=\mathbf{Y}^{+}-\mathbf{Y}$, where $\mathbf{Y}^{+}$ denotes the updated factor. The corresponding multiplicative update is $\mathbf{Y}^{+}=\mathbf{Y}*\frac{\mathbf{U}^\top\mathbf{X}\mathbf{V}^\top}{\mathbf{P}\mathbf{Y}\mathbf{Q}}$. Since $f$ is quadratic in $\mathbf{Y}$, this update gives
    \begin{align*}
        f(\mathbf{Y}^{+})-f(\mathbf{Y})
        &=\langle\nabla_{\mathbf{Y}}f,\mathbf{E}\rangle_F
        +\operatorname{tr}(\mathbf{E}^\top\mathbf{P}\mathbf{E}\mathbf{Q})\\
        &=-2\sum_{i,j:Y_{ij}>0}
        \frac{(\mathbf{P}\mathbf{Y}\mathbf{Q})_{ij}}{Y_{ij}}E_{ij}^2
        +\operatorname{tr}(\mathbf{E}^\top\mathbf{P}\mathbf{E}\mathbf{Q}),
    \end{align*}
    where $\langle\cdot,\cdot\rangle_F$ denotes the Frobenius inner product. Since $\mathbf{P}$ and $\mathbf{Q}$ are symmetric and entrywise nonnegative, applying $2ab\leq a^2+b^2$ yields
    \begin{align*}
        \operatorname{tr}(\mathbf{E}^\top\mathbf{P}\mathbf{E}\mathbf{Q})
        &=\sum_{i,j,k,l}P_{ik}Q_{jl}E_{ij}E_{kl}\\
        &\leq\frac{1}{2}
        \sum_{\substack{i,j,k,l:\\Y_{ij}>0,\,Y_{kl}>0}}
        P_{ik}Q_{jl}Y_{ij}Y_{kl}
        \left(\frac{E_{ij}^2}{Y_{ij}^2}
        +\frac{E_{kl}^2}{Y_{kl}^2}\right)\\
        &=\sum_{i,j:Y_{ij}>0}
        \frac{(\mathbf{P}\mathbf{Y}\mathbf{Q})_{ij}}{Y_{ij}}E_{ij}^2,
    \end{align*}
    where $E_{ij}=0$ whenever $Y_{ij}=0$. Consequently,
    \begin{align*}
        f(\mathbf{Y}^{+})-f(\mathbf{Y})\leq-\sum_{i,j:Y_{ij}>0}\frac{(\mathbf{P}\mathbf{Y}\mathbf{Q})_{ij}}{Y_{ij}}E_{ij}^2\leq0.
    \end{align*}

    The updates of $\mathbf{B}^{(v)}$ and $\mathbf{C}^{(v)}$ correspond to the case $\mathbf{U}=\mathbf{I}$, whereas the update of $\mathbf{Z}_m^{(v)}$ corresponds to $\mathbf{U}=(\mathbf{C}^{(v)}\odot\mathbf{B}^{(v)})\mathbf{\Phi}_m^{(v)}$ and $\mathbf{V}=\mathbf{H}_m^{(v)}$ for tensor-valued views, with $\mathbf{C}^{(v)}\odot\mathbf{B}^{(v)}$ replaced by $\mathbf{B}^{(v)}$ for matrix-valued views. Thus, Eqs.~\eqref{eq:subBC_update}, \eqref{eq:subB_matrix}, and \eqref{eq:subZm_update} do not increase their corresponding reconstruction terms. Since the view weights are nonnegative and the graph regularization terms are independent of these factors, these updates do not increase $F$.

    \emph{(ii) Update of $\mathbf{H}$.}
    Let $w^{(v)}=(\alpha^{(v)})^\gamma$, $\mathbf{T}^{(v)}=(\mathbf{C}^{(v)}\odot\mathbf{B}^{(v)})\mathbf{\Phi}^{(v)}$, and $\mathbf{Y}^{(v)}=\mathbf{X}_{(3)}^{(v)\top}$ for tensor-valued views, with $\mathbf{T}^{(v)}=\mathbf{B}^{(v)}\mathbf{\Phi}^{(v)}$ and $\mathbf{Y}^{(v)}=\mathbf{X}^{(v)}$ for matrix-valued views. Define $\bar{\mathbf{S}}=\sum_v w^{(v)}\mathbf{T}^{(v)\top}\mathbf{T}^{(v)}$, $\bar{\mathbf{D}}=\sum_v w^{(v)}\mathbf{D}^{(v)}$, $\bar{\mathbf{W}}=\sum_v w^{(v)}\mathbf{W}^{(v)}$, and $\bar{\mathbf{L}}=\bar{\mathbf{D}}-\bar{\mathbf{W}}$. The subproblem in Eq.~\eqref{eq:subHM} is then
    $f(\mathbf{H})=\sum_v w^{(v)}\|\mathbf{Y}^{(v)}-\mathbf{T}^{(v)}\mathbf{H}\|_F^2+\beta\operatorname{tr}(\mathbf{H}\bar{\mathbf{L}}\mathbf{H}^\top)$.

    Let $\mathbf{E}=\mathbf{H}^{+}-\mathbf{H}$, where $\mathbf{H}^{+}$ is obtained from Eq.~\eqref{eq:subHM_update}. Since $f$ is quadratic in $\mathbf{H}$, we have
    \begin{align*}
        f(\mathbf{H}^{+})-f(\mathbf{H})
        &=\langle\nabla_{\mathbf{H}}f,\mathbf{E}\rangle_F
        +\operatorname{tr}(\mathbf{E}^\top\bar{\mathbf{S}}\mathbf{E})
        +\beta\operatorname{tr}(\mathbf{E}\bar{\mathbf{L}}\mathbf{E}^\top)\\
        &=-2\sum_{i,j:H_{ij}>0}
        \left(\frac{(\bar{\mathbf{S}}\mathbf{H})_{ij}}{H_{ij}}
        +\beta\bar D_{jj}\right)E_{ij}^2
        +\operatorname{tr}(\mathbf{E}^\top\bar{\mathbf{S}}\mathbf{E})
        +\beta\operatorname{tr}(\mathbf{E}\bar{\mathbf{L}}\mathbf{E}^\top),
    \end{align*}
    where the second equality follows from the multiplicative update in Eq.~\eqref{eq:subHM_update}.

    Since $\bar{\mathbf{S}}$ is symmetric and entrywise nonnegative, the same inequality used in (i) gives $\operatorname{tr}(\mathbf{E}^\top\bar{\mathbf{S}}\mathbf{E})\leq\sum_{i,j:H_{ij}>0}\frac{(\bar{\mathbf{S}}\mathbf{H})_{ij}}{H_{ij}}E_{ij}^2$. By the graph construction in Section~\ref{sec:graph}, each $\mathbf{W}^{(v)}$ is symmetric and entrywise nonnegative, with $\mathbf{D}^{(v)}=\operatorname{diag}(\mathbf{W}^{(v)}\mathbf{1}_N)$. Hence, $\bar{\mathbf{D}}+\bar{\mathbf{W}}\succeq0$ because $x^\top(\bar{\mathbf{D}}+\bar{\mathbf{W}})x=\frac{1}{2}\sum_{i,j}\bar W_{ij}(x_i+x_j)^2\geq0$ for any $x\in\mathbb{R}^N$. Hence, $\bar{\mathbf{L}}\preceq2\bar{\mathbf{D}}$, implying $\operatorname{tr}(\mathbf{E}\bar{\mathbf{L}}\mathbf{E}^\top)\leq2\sum_{i,j}\bar D_{jj}E_{ij}^2$. Combining these inequalities and noting that $E_{ij}=0$ whenever $H_{ij}=0$ yields
    \begin{align*}
        f(\mathbf{H}^{+})-f(\mathbf{H})
        \leq-\sum_{i,j:H_{ij}>0}
        \frac{(\bar{\mathbf{S}}\mathbf{H})_{ij}}{H_{ij}}E_{ij}^2
        \leq0.
    \end{align*}
    Therefore, the update of $\mathbf{H}$ does not increase $F$.

    \emph{(iii) Update of $\alpha$.}
    With all factor matrices fixed, the objective reduces to $F=\sum_v(\alpha^{(v)})^\gamma\hat R^{(v)}$. Under the stated assumptions, Eq.~\eqref{eq:subalph_update} gives the unique global minimizer of the view-weight subproblem over the simplex. Hence, this update does not increase $F$.

    Combining (i)--(iii) yields $F(\Theta^{t+1})\leq F(\Theta^t)$. Furthermore, $F(\Theta^t)\geq0$ because the reconstruction errors and view weights are nonnegative and each graph Laplacian is positive semidefinite. Therefore, the nonincreasing sequence $\{F(\Theta^t)\}$ converges to a finite nonnegative limit.
\end{proof}

Proposition~\ref{prop:monotone} establishes the convergence of the objective values under the exact updates. Numerical safeguards and finite-precision arithmetic may affect the monotonicity of the computed objective values. For the exact multiplicative updates, zero factor entries are kept at zero, including when the corresponding denominator is zero.

\subsubsection{Computational complexity}

We analyze the arithmetic cost of one iteration of Algorithm~\ref{alg:GDTD-MVC} for dense views. Let $d_v=I_vJ_v$ and $s_v=I_v+J_v$ for tensor-valued views, and $d_v=s_v=I_v$ for matrix-valued views, where $d_v$ is the number of entries per participant and $s_v$ is the total size of the feature modes. With $p_0=R$, define $\bar p=\max_{0\leq m\leq M}p_m$ and $\pi_M=\sum_{m=1}^{M}(Rp_{m-1}+p_{m-1}p_m+p_m^2)$. Recall that each $\mathbf{W}^{(v)}$ has at most $2kN$ nonzero entries (Section~\ref{sec:graph}).

\begin{proposition}[Per-iteration complexity]\label{prop:complexity}
    Let $M\geq1$ and $\bar p\leq N$. Assuming sparse storage and computation for the graph matrices and reuse of intermediate matrix products as described below, one iteration of Algorithm~\ref{alg:GDTD-MVC} requires
    \begin{equation*}
        \mathcal O\left(
        \sum_{v=1}^{V}
        \left(
        d_vNR+(s_v+N)R^2+N\pi_M+kNp_M
        \right)
        \right)
    \end{equation*}
    arithmetic operations.
\end{proposition}

The bound follows from the costs of the following operations.

\textbf{Feature factors}. A tensor-valued view requires three matricized-tensor times Khatri--Rao products (MTTKRPs) per iteration: $\mathbf{X}^{(v)}_{(1)}(\mathbf{A}^{(v)}\odot\mathbf{C}^{(v)})$ and $\mathbf{X}^{(v)}_{(2)}(\mathbf{A}^{(v)}\odot\mathbf{B}^{(v)})$ for Eq.~\eqref{eq:subBC_update}, and the sample-mode product $(\mathbf{C}^{(v)}\odot\mathbf{B}^{(v)})^\top\mathbf{X}^{(v)\top}_{(3)}$ for the subsequent updates. A matrix-valued view requires the corresponding products $\mathbf{X}^{(v)}\mathbf{A}^{(v)}$ and $\mathbf{B}^{(v)\top}\mathbf{X}^{(v)}$. Each product costs $\mathcal O(d_vNR)$. Computing the Gram matrices and the remaining products in the denominators of Eqs.~\eqref{eq:subBC_update} and \eqref{eq:subB_matrix} costs $\mathcal O((s_v+N)R^2)$. After updating the feature factors, the sample-mode product and $\mathbf{G}^{(v)}$ can be computed once and reused in the subsequent updates.

\textbf{Layer factors and shared representation}. Since the layer factors are updated in ascending order of $m$, the representations $\mathbf{H}_m^{(v)}$ can be reused from the previous iteration, while $\mathbf{\Phi}_m^{(v)}$ is accumulated using the updated layer factors. For layer $m$, multiplying $\mathbf{\Phi}_m^{(v)\top}$ by the cached sample-mode product and then by $\mathbf{H}_m^{(v)\top}$, together with computing $\mathbf{H}_m^{(v)}\mathbf{H}_m^{(v)\top}$, costs $\mathcal O(N(Rp_{m-1}+p_{m-1}p_m+p_m^2))$. The remaining products in Eq.~\eqref{eq:subZm_update}, including the accumulation of $\mathbf{\Phi}_m^{(v)}$, cost $\mathcal O(\bar p(Rp_{m-1}+p_{m-1}p_m+p_m^2))$. Under $\bar p\leq N$, updating all layer factors therefore costs $\mathcal O(N\pi_M)$ per view.

For the shared representation update in Eq.~\eqref{eq:subHM_update}, the reconstruction terms cost $\mathcal O(NRp_M+Np_M^2+R^2p_M+Rp_M^2)$ when $\mathbf{\Phi}^{(v)\top}\mathbf{G}^{(v)}\mathbf{\Phi}^{(v)}$ is formed before multiplication by $\mathbf{H}$. The graph products $\mathbf{H}\mathbf{W}^{(v)}$ and $\mathbf{H}\mathbf{D}^{(v)}$ cost $\mathcal O(kNp_M)$ and $\mathcal O(Np_M)$, respectively. After updating $\mathbf{H}$, recomputing the representations recursively as $\mathbf{H}_m^{(v)}=\mathbf{Z}_{m+1}^{(v)}\mathbf{H}_{m+1}^{(v)}$ and computing $\mathbf{A}^{(v)\top}=\mathbf{\Phi}^{(v)}\mathbf{H}$ costs $\mathcal O(N\sum_{m=2}^{M}p_{m-1}p_m+NRp_M)$. Apart from the graph products, these costs are absorbed into $\mathcal O(N\pi_M)$.

\textbf{View weights}. Using the identity $\|\mathbf X-\mathbf Y\|_F^2=\|\mathbf X\|_F^2-2\langle\mathbf X,\mathbf Y\rangle_F+\|\mathbf Y\|_F^2$, where $\langle\cdot,\cdot\rangle_F$ denotes the Frobenius inner product, the reconstruction error $R^{(v)}$ can be evaluated without explicitly reconstructing the view. By precomputing the data norm and reusing the sample-mode product and $\mathbf{G}^{(v)}$, the additional cost is dominated by computing $\mathbf{A}^{(v)\top}\mathbf{A}^{(v)}$, which requires $\mathcal O(NR^2)$ operations. The graph regularization term can be evaluated as $\operatorname{tr}(\mathbf{H}\mathbf{L}^{(v)}\mathbf{H}^\top)=\langle\mathbf{H}\mathbf{L}^{(v)},\mathbf{H}\rangle_F$ in $\mathcal O(kNp_M)$ operations using sparse graph matrices. Once the view costs $\hat R^{(v)}$ have been computed, updating the view weights in Eq.~\eqref{eq:subalph_update} requires $\mathcal O(V)$ additional operations.

For high-dimensional views with moderate ranks and layer widths, the data-dependent term $d_vNR$ typically dominates the computational cost. When the number of views, feature dimensions, ranks, layer widths, number of layers, and graph neighborhood size are fixed, the per-iteration cost scales linearly with $N$. When the data-dependent term dominates, tensor factorization and matrix factorization of the flattened view have the same leading-order arithmetic complexity at the same rank $R$. However, retaining the tensor structure requires $R(I_v+J_v)$ feature-factor parameters instead of $RI_vJ_v$ for the flattened representation. This can reduce the number of feature-factor parameters without increasing the order of the dominant data-dependent cost. The complexity bound excludes graph construction, initialization, and the final $k$-means clustering step. In particular, computing all pairwise distances for graph construction requires $\mathcal{O}(N^2d_v)$ operations per view. Thus, the linear dependence on $N$ applies only to the per-iteration optimization cost rather than the entire clustering procedure.

\bibliographystyle{apacite}
\bibliography{refer} 	

@article{zhao2023robust,
  title={Robust coupled tensor decomposition and feature extraction for multimodal medical data},
  author={Zhao, Meng and Reisi Gahrooei, Mostafa and Gaw, Nathan},
  journal={IISE Transactions on Healthcare Systems Engineering},
  volume={13},
  number={2},
  pages={117--131},
  year={2023},
  publisher={Taylor \& Francis}
}

@article{zhao2024fedpar,
  title={FedPAR: Federated PARAFAC2 tensor factorization for computational phenotyping},
  author={Zhao, Meng and Reisi Gahrooei, Mostafa},
  journal={IISE Transactions on Healthcare Systems Engineering},
  volume={14},
  number={3},
  pages={264--275},
  year={2024},
  publisher={Taylor \& Francis}
}

@article{rani2025machine,
  title={Machine learning-powered smart healthcare systems in the era of big data: Applications, diagnostic insights, challenges, and ethical implications},
  author={Rani, Sita and Kumar, Raman and Panda, BS and Kumar, Rajender and Muften, Nafaa Farhan and Abass, Mayada Ahmed and Lozanovi{\'c}, Jasmina},
  journal={Diagnostics},
  volume={15},
  number={15},
  pages={1914},
  year={2025},
  publisher={MDPI},
  doi={10.3390/diagnostics15151914}
}

@article{kolda2009tensor,
  title={Tensor decompositions and applications},
  author={Kolda, Tamara G and Bader, Brett W},
  journal={SIAM Review},
  volume={51},
  number={3},
  pages={455--500},
  year={2009},
  publisher={SIAM},
  doi={10.1137/07070111X}
}

@article{liu2017regularized,
  title={Regularized non-negative matrix factorization for identifying differentially expressed genes and clustering samples: A survey},
  author={Liu, Jin-Xing and Wang, Dong and Gao, Ying-Lian and Zheng, Chun-Hou and Xu, Yong and Yu, Jiguo},
  journal={IEEE/ACM Transactions on Computational Biology and Bioinformatics},
  volume={15},
  number={3},
  pages={974--987},
  year={2018},
  publisher={IEEE},
  doi={10.1109/TCBB.2017.2665557}
}

@article{cai2010graph,
  title={Graph regularized nonnegative matrix factorization for data representation},
  author={Cai, Deng and He, Xiaofei and Han, Jiawei and Huang, Thomas S},
  journal={IEEE Transactions on Pattern Analysis and Machine Intelligence},
  volume={33},
  number={8},
  pages={1548--1560},
  year={2011},
  publisher={IEEE},
  doi={10.1109/TPAMI.2010.231}
}

@inproceedings{lee2000algorithms,
  title={Algorithms for non-negative matrix factorization},
  author={Lee, Daniel and Seung, H Sebastian},
  booktitle={Advances in Neural Information Processing Systems},  pages={556--562},
  volume={13},
  year={2000},
  url={https://proceedings.neurips.cc/paper_files/paper/2000/hash/f9d1152547c0bde01830b7e8bd60024c-Abstract.html}
}

@article{yang2018multi,
  title={Multi-view clustering: A survey},
  author={Yang, Yan and Wang, Hao},
  journal={Big Data Mining and Analytics},
  volume={1},
  number={2},
  pages={83--107},
  year={2018},
  publisher={TUP},
  doi={10.26599/BDMA.2018.9020003}
}

@article{ou2016multi,
  title={Multi-view non-negative matrix factorization by patch alignment framework with view consistency},
  author={Ou, Weihua and Yu, Shujian and Li, Gai and Lu, Jian and Zhang, Kesheng and Xie, Gang},
  journal={Neurocomputing},
  volume={204},
  pages={116--124},
  year={2016},
  publisher={Elsevier},
  doi={10.1016/j.neucom.2015.09.133}
}

@article{li2020deep,
  title={Deep graph regularized non-negative matrix factorization for multi-view clustering},
  author={Li, Jianqiang and Zhou, Guoxu and Qiu, Yuning and Wang, Yanjiao and Zhang, Yu and Xie, Shengli},
  journal={Neurocomputing},
  volume={390},
  pages={108--116},
  year={2020},
  publisher={Elsevier},
  doi={10.1016/j.neucom.2019.12.054}
}

@incollection{grozavu2022multi,
  title={Multi-view clustering based on non-negative matrix factorization},
  author={Grozavu, Nistor and Matei, Basarab and Bennani, Youn{\`e}s and Benlamine, Kaoutar},
  booktitle={Recent advancements in multi-view data analytics},
  pages={177--200},
  year={2022},
  publisher={Springer},
  doi={10.1007/978-3-030-95239-6_7},
  editor={Pedrycz, Witold and Chen, Shyi-Ming}
}

@inproceedings{zhao2017multi,
	author    = {Zhao, Handong and Ding, Zhengming and Fu, Yun},
	booktitle = {Proceedings of the {AAAI} conference on artificial intelligence},
	title     = {Multi-view clustering via deep matrix factorization},
	volume    = {31},
	year      = {2017},
  doi={10.1609/aaai.v31i1.10867},
  publisher={Association for the Advancement of Artificial Intelligence (AAAI)}
}

@inproceedings{feng2024multi,
  title={Multi-view clustering based on deep non-negative tensor factorization},
  author={Feng, Wei and Wei, Dongyuan and Wang, Qianqian and Dong, Bo and Gao, Quanxue},
  booktitle={Proceedings of the 32nd {ACM} international conference on multimedia},
  pages={1130--1138},
  year={2024},
  doi={10.1145/3664647.3681417},
  publisher={ACM}
}

@inproceedings{zhang2021multi,
  title={Multi-view clustering via deep matrix factorization and partition alignment},
  author={Zhang, Chen and Wang, Siwei and Liu, Jiyuan and Zhou, Sihang and Zhang, Pei and Liu, Xinwang and Zhu, En and Zhang, Changwang},
  booktitle={Proceedings of the 29th {ACM} international conference on multimedia},
  pages={4156--4164},
  year={2021},
  doi={10.1145/3474085.3475548},
  publisher={ACM}
}

@article{franzosa2018species,
  title={Species-level functional profiling of metagenomes and metatranscriptomes},
  author={Franzosa, Eric A. and McIver, Lauren J. and Rahnavard, Gholamali and Thompson, Luke R. and Schirmer, Melanie and Weingart, George and Lipson, Karen Schwarzberg and Knight, Rob and Caporaso, J. Gregory and Segata, Nicola and Huttenhower, Curtis},
  journal={Nature Methods},
  volume={15},
  number={11},
  pages={962--968},
  year={2018},
  publisher={Nature Publishing Group US New York},
  doi={10.1038/s41592-018-0176-y}
}

@article{mitra2020multi,
  title={Multi-view clustering for multi-omics data using unified embedding},
  author={Mitra, Sayantan and Saha, Sriparna and Hasanuzzaman, Mohammed},
  journal={Scientific reports},
  volume={10},
  number={1},
  pages={13654},
  year={2020},
  publisher={Nature Publishing Group UK London}
}

@article{al2022multiview,
  title={Multiview clustering of multi-omics data integration by using a penalty model},
  author={Al-Kuhali, Hamas A and Shan, Ma and Hael, Mohanned Abduljabbar and Al-Hada, Eman A and Al-Murisi, Shamsan A and Al-Kuhali, Ahmed A and Aldaifl, Ammar AQ and Amin, Mohammed Elmustafa},
  journal={BMC bioinformatics},
  volume={23},
  number={1},
  pages={288},
  year={2022},
  publisher={Springer}
}

@article{zhang2018multi,
  title={Multi-view clustering based on graph-regularized nonnegative matrix factorization for object recognition},
  author={Zhang, Xinyu and Gao, Hongbo and Li, Guopeng and Zhao, Jianhui and Huo, Jianghao and Yin, Jialun and Liu, Yuchao and Zheng, Li},
  journal={Information Sciences},
  volume={432},
  pages={463--478},
  year={2018},
  publisher={Elsevier}
}

@inproceedings{liu2023adaptive,
  title={Adaptive weighted multi-view clustering},
  author={Liu, Shuo Shuo and Lin, Lin},
  booktitle={Conference on health, inference, and learning},
  pages={19--36},
  year={2023},
  organization={PMLR}
}

@article{acar2011all,
  title={All-at-once optimization for coupled matrix and tensor factorizations},
  author={Acar, Evrim and Kolda, Tamara G and Dunlavy, Daniel M},
  journal={arXiv preprint arXiv:1105.3422},
  year={2011}
}

@inproceedings{zhang2015low,
  title={Low-rank tensor constrained multiview subspace clustering},
  author={Zhang, Changqing and Fu, Huazhu and Liu, Si and Liu, Guangcan and Cao, Xiaochun},
  booktitle={Proceedings of the IEEE international conference on computer vision},
  pages={1582--1590},
  year={2015}
}

@inproceedings{feng2024federated,
  title={Federated Multi-View Clustering via Tensor Factorization.},
  author={Feng, Wei and Wu, Zhenwei and Wang, Qianqian and Dong, Bo and Tao, Zhiqiang and Gao, Quanxue},
  booktitle={IJCAI},
  pages={3962--3970},
  year={2024}
}

@inproceedings{liu2013multi,
  title={Multi-view clustering via joint nonnegative matrix factorization},
  author={Liu, Jialu and Wang, Chi and Gao, Jing and Han, Jiawei},
  booktitle={Proceedings of the 2013 SIAM international conference on data mining},
  pages={252--260},
  year={2013},
  organization={SIAM}
}

@inproceedings{trigeorgis2014deep,
  title={A deep semi-nmf model for learning hidden representations},
  author={Trigeorgis, George and Bousmalis, Konstantinos and Zafeiriou, Stefanos and Schuller, Bjoern},
  booktitle={International conference on machine learning},
  pages={1692--1700},
  year={2014},
  organization={PMLR}
}

@article{chao2021survey,
  title={A survey on multiview clustering},
  author={Chao, Guoqing and Sun, Shiliang and Bi, Jinbo},
  journal={IEEE transactions on artificial intelligence},
  volume={2},
  number={2},
  pages={146--168},
  year={2021},
  publisher={IEEE}
}

@article{acosta2022multimodal,
  title={Multimodal biomedical {AI}},
  author={Acosta, Juli{\'a}n N. and Falcone, Guido J. and Rajpurkar, Pranav and Topol, Eric J.},
  journal={Nature Medicine},
  volume={28},
  pages={1773--1784},
  year={2022},
  doi={10.1038/s41591-022-01981-2}
}

@article{huang2020fusion,
  title={Fusion of medical imaging and electronic health records using deep learning: a systematic review and implementation guidelines},
  author={Huang, Shih-Cheng and Pareek, Anuj and Seyyedi, Saeed and Banerjee, Imon and Lungren, Matthew P.},
  journal={npj Digital Medicine},
  volume={3},
  pages={136},
  year={2020},
  doi={10.1038/s41746-020-00341-z}
}

@inproceedings{ho2014marble,
  title={Marble: high-throughput phenotyping from electronic health records via sparse nonnegative tensor factorization},
  author={Ho, Joyce C and Ghosh, Joydeep and Sun, Jimeng},
  booktitle={Proceedings of the 20th ACM SIGKDD international conference on Knowledge discovery and data mining},
  pages={115--124},
  year={2014}
}

@article{becker2023unsupervised,
  title={Unsupervised EHR-based phenotyping via matrix and tensor decompositions},
  author={Becker, Florian and Smilde, Age K and Acar, Evrim},
  journal={Wiley Interdisciplinary Reviews: Data Mining and Knowledge Discovery},
  pages={e1494},
  year={2023},
  publisher={Wiley Online Library}
}

@article{hasin2017multi,
  title={Multi-omics approaches to disease},
  author={Hasin, Yehudit and Seldin, Marcus and Lusis, Aldons},
  journal={Genome Biology},
  volume={18},
  pages={83},
  year={2017},
  doi={10.1186/s13059-017-1215-1}
}

@article{wang2014similarity,
  title={Similarity network fusion for aggregating data types on a genomic scale},
  author={Wang, Bo and Mezlini, Aziz M. and Demir, Feyyaz and Fiume, Marc and Tu, Zhuowen and Brudno, Michael and Haibe-Kains, Benjamin and Goldenberg, Anna},
  journal={Nature Methods},
  volume={11},
  number={3},
  pages={333--337},
  year={2014},
  doi={10.1038/nmeth.2810}
}

@article{rappoport2018multi,
  title={Multi-omic and multi-view clustering algorithms: review and cancer benchmark},
  author={Rappoport, Nimrod and Shamir, Ron},
  journal={Nucleic Acids Research},
  volume={46},
  number={20},
  pages={10546--10562},
  year={2018},
  doi={10.1093/nar/gky889}
}

@article{lloyd2019multi,
  title={Multi-omics of the gut microbial ecosystem in inflammatory bowel diseases},
  author={Lloyd-Price, Jason and Arze, Cesar and Ananthakrishnan, Ashwin N and Schirmer, Melanie and Avila-Pacheco, Julian and Poon, Tiffany W and Andrews, Elizabeth and Ajami, Nadim J and Bonham, Kevin S and Brislawn, Colin J and others},
  journal={Nature},
  volume={569},
  number={7758},
  pages={655--662},
  year={2019},
  publisher={Nature Publishing Group UK, London}
}

@article{lin2014meta,
  title={Meta-analysis: fecal calprotectin for assessment of inflammatory bowel disease activity},
  author={Lin, Jin-Feng and Chen, Jin-Min and Zuo, Jun-Hua and Yu, Allen and Xiao, Zhu-Jun and Deng, Fei-Hong and Nie, Biao and Jiang, Bo},
  journal={Inflammatory bowel diseases},
  volume={20},
  number={8},
  pages={1407--1415},
  year={2014},
  publisher={Oxford University Press, Oxford, UK}
}

@article{singh2025predictive,
  title={Predictive accuracy of fecal calprotectin for histologic remission in ulcerative colitis},
  author={Singh, Arshdeep and Bhardwaj, Arshia and Sharma, Riya and Kahlon, Bhavjeet Kaur and Dhaliwal, Ashvin Singh and Singh, Dharmatma and Kaur, Simranjeet and Jain, Devanshi and Bansal, Namita and Mahajan, Ramit and others},
  journal={Intestinal research},
  volume={23},
  number={2},
  pages={144--156},
  year={2025},
  publisher={Korean Association for the Study of Intestinal Diseases}
}

@article{wang2012nonnegative,
  title={Nonnegative matrix factorization: A comprehensive review},
  author={Wang, Yu-Xiong and Zhang, Yu-Jin},
  journal={IEEE Transactions on knowledge and data engineering},
  volume={25},
  number={6},
  pages={1336--1353},
  year={2012},
  publisher={IEEE}
}

@article{yilmaz2011generalised,
  title={Generalised coupled tensor factorisation},
  author={Y{\i}lmaz, Kenan and Cemgil, Ali and Simsekli, Umut},
  journal={Advances in neural information processing systems},
  volume={24},
  year={2011}
}

@article{lahat2015multimodal,
  title={Multimodal data fusion: an overview of methods, challenges, and prospects},
  author={Lahat, Dana and Adali, T{\"u}lay and Jutten, Christian},
  journal={Proceedings of the IEEE},
  volume={103},
  number={9},
  pages={1449--1477},
  year={2015},
  publisher={IEEE}
}

@article{sorensen2015coupled,
  title={Coupled canonical polyadic decompositions and (coupled) decompositions in multilinear rank-(L\_r,n,L\_r,n,1) terms---part I: Uniqueness},
  author={S{\o}rensen, Mikael and De Lathauwer, Lieven De},
  journal={SIAM Journal on Matrix Analysis and Applications},
  volume={36},
  number={2},
  pages={496--522},
  year={2015},
  publisher={SIAM}
}

@article{schenker2020flexible,
  title={A flexible optimization framework for regularized matrix-tensor factorizations with linear couplings},
  author={Schenker, Carla and Cohen, Jeremy E and Acar, Evrim},
  journal={IEEE Journal of Selected Topics in Signal Processing},
  volume={15},
  number={3},
  pages={506--521},
  year={2020},
  publisher={IEEE}
}

@article{haberman2014pediatric,
  title={Pediatric Crohn disease patients exhibit specific ileal transcriptome and microbiome signature},
  author={Haberman, Yael and Tickle, Timothy L and Dexheimer, Phillip J and Kim, Mi-Ok and Tang, Dora and Karns, Rebekah and Baldassano, Robert N and Noe, Joshua D and Rosh, Joel and Markowitz, James and others},
  journal={The Journal of clinical investigation},
  volume={124},
  number={8},
  pages={3617--3633},
  year={2014},
  publisher={American Society for Clinical Investigation}
}

@article{ungaro2017ulcerative,
  title={Ulcerative colitis},
  author={Ungaro, Ryan and Mehandru, Saurabh and Allen, Patrick B and Peyrin-Biroulet, Laurent and Colombel, Jean-Fr{\'e}d{\'e}ric},
  journal={The Lancet},
  volume={389},
  number={10080},
  pages={1756--1770},
  year={2017},
  publisher={Elsevier},
  doi={10.1016/S0140-6736(16)32126-2}
}

@article{satsangi2006montreal,
  title={The Montreal classification of inflammatory bowel disease: controversies, consensus, and implications},
  author={Satsangi, J1 and Silverberg, MS and Vermeire, Severine and Colombel, JF16698746},
  journal={Gut},
  volume={55},
  number={6},
  pages={749--753},
  year={2006},
  publisher={BMJ Publishing Group Ltd and British Society of Gastroenterology}
}

@article{franzosa2019gut,
  title={Gut microbiome structure and metabolic activity in inflammatory bowel disease},
  author={Franzosa, Eric A and Sirota-Madi, Alexandra and Avila-Pacheco, Julian and Fornelos, Nadine and Haiser, Henry J and Reinker, Stefan and Vatanen, Tommi and Hall, A Brantley and Mallick, Himel and McIver, Lauren J and others},
  journal={Nature microbiology},
  volume={4},
  number={2},
  pages={293--305},
  year={2019},
  publisher={Nature Publishing Group UK, London}
}
\end{document}